\documentclass{article}

\usepackage[main, final]{neurips_2026}

\usepackage[utf8]{inputenc} % allow utf-8 input
\usepackage[T1]{fontenc}    % use 8-bit T1 fonts
\usepackage{hyperref}       % hyperlinks
\usepackage{url}            % simple URL typesetting
\usepackage{booktabs}       % professional-quality tables
\usepackage{amsfonts}       % blackboard math symbols
\usepackage{nicefrac}       % compact symbols for 1/2, etc.
\usepackage{microtype}      % microtypography
\usepackage{xcolor}         % colors
\usepackage{graphicx}
\graphicspath{{./}{../}{NeurIPS26/}{Figures/sahani/}{../Figures/sahani/}}

\usepackage{amsmath}
\usepackage{amsthm}

\usepackage{algorithm}
\usepackage{algorithmic}

\newtheorem{theorem}{Theorem}[section]
\newtheorem{lemma}[theorem]{Lemma}
\newtheorem{proposition}[theorem]{Proposition}
\newtheorem{assumption}[theorem]{Assumption}

\newcommand{\appropto}{\mathrel{\vcenter{
  \offinterlineskip\halign{\hfil$##$\cr
    \propto\cr\noalign{\kern2pt}\sim\cr\noalign{\kern-2pt}}}}}
 \newcommand{\norm}[1]{\left\lVert#1\right\rVert}
 \usepackage{subcaption}
 
\title{Beyond Langevin: Sampling Multimodal Densities using the Witten Laplacian on 1-forms}

\author{%
Sahani Pathiraja\\
  School of Mathematics and Statistics\\
  UNSW Sydney \\
  Kensington, NSW, Australia \\
  \texttt{s.pathiraja@unsw.edu.au} \\
  \And
   Panos Parpas \\
   Department of Computing \\
   Imperial College London \\
   London, UK \\
   \texttt{panos.parpas@imperial.ac.uk} \\
}

\begin{document}

\maketitle

\begin{abstract}
  We introduce a new algorithm to sample from a probability density $\pi \propto e^{-V}$ with $V(x): \mathbb{R}^d \rightarrow \mathbb{R}$ a strongly multi-modal potential.  Such distributions are challenging to sample from using standard gradient based methods, as exploration typically relies on inefficient diffusions.  Inspired by connections between Schrodinger operators, Langevin diffusions  and Morse theory,  we develop a particle based method that exploits fast relaxation to transition pathways of the so-called Witten PDE on 1-forms.  Once pathways joining modes are sufficiently well explored, the method relaxes to inexpensive Langevin dynamics for sampling within approximately convex basins.  Numerical experiments demonstrate superior performance over conventional gradient based and interacting particle sampling methods and competitive performance at lower cost compared to a state of the art method, parallel tempering. 
\end{abstract}

%TLDR: We propose a new particle based sampling method inspired by connections between Schrodinger operators and Morse Theory to improve sampling of multimodal target densities.

\section{Introduction}
Sampling from a target density of the form $\pi(x) \propto e^{- V(x)}$ with $V(x): \mathbb{R}^d \rightarrow \mathbb{R}$ is a classical problem in Bayesian statistics, variational inference, as well as in other areas of the physical sciences such as molecular dynamics. Gradient based methods involve interpreting the sampling problem as optimisation in the space of probability measures \cite{wibisono2018sampling}.  The classical overdamped Langevin dynamics is one such example, given by
\begin{align}
    \label{eq:old}
    dX_t = -\nabla V(X_t)dt + \sqrt{2\beta^{-1}}dW_t, 
\end{align}
where $\beta$ is the inverse temperature and $W_t$ is a standard $d$-dimensional Wiener process.  The associated Fokker-Planck equation, 
\begin{align}
    \label{eq:fokkerplanck}
    \partial_t \rho_t = \nabla \cdot (\rho_t \nabla V) + \beta^{-1}\Delta \rho_t  =:\mathcal{L}^\ast \rho_t, 
\end{align}
describes the evolution of the density of $X_t$, $\rho_t$, and under mild conditions on the potential $V$, has invariant density $\rho_\infty(x) \propto e^{-\beta \, V(x)}$, where the case $\beta = 1$ corresponds to the target $\pi$.  It is also well-known that the convergence rate of \eqref{eq:fokkerplanck} to $\pi$ can be prohibitively slow when $V(x)$ is highly multi-modal. This is in part due to the reliance on pure Brownian motion to escape from low energy states, requiring a sequence of rare transitions particularly at low temperatures.  Several strategies have been proposed in the literature to combat this issue, including but not limited to annealed Langevin and tempering strategies \cite{Chehab2024,NEURIPS2019_3001ef25,neal1993mcmc,Marinari1992SimulatedTempering}, biasing the target to reduce energy barriers as in umbrella sampling \cite{TorrieValleau1977Umbrella}, replica exchange/parallel tempering \cite{geyer1991markov} and temperature annealing in context of non-reversible diffusions such as Hamiltonian Monte Carlo \cite{tawn2021annealedleappoint}. More recent approaches include incorporating birth-death dynamics into Langevin algorithms \cite{crucipathi2025,Lu2019,lu2023birth, Pathiraja2024}, which fundamentally rely on a Fisher-Rao rather than pure Wasserstein geometry for the gradient flow, which has theoretical convergence rates independent of the potential \cite{lu2023birth}.  Several works have also recognised the value of incorporating higher order gradient information into sampling algorithms, notably, Riemannian manifold MALA \cite{girolami2011riemann} and its variants as well as other methods that rely on preconditioning with the Hessian matrix of $V$ \cite{geweke2003sampling, martin2012stochastic, qi2002hessian} and more recently with a global Fisher information matrix \cite{titsias2023optimalpreconditioning}.  Classical methods involving preconditioning can require the addition of a further third derivative drift term which can be prohibitively expensive.

We instead focus on investigating transition pathways.  In overdamped Langevin dyanmics, it is known that as the temperature $\beta^{-1}$ becomes small, the most probable transition path between modes of $\pi$ is the path that passes through the lowest energy barrier between modes, which is typically a path that passes through an index-1 saddle point of $V$.  This phenomenon has been the subject of intense research in the fields of Transition Path Theory \cite{Vanden-Eijnden2006,E2006TheoryTransitionPaths}.  This point of view has been analysed in the case of index-$k$ saddle points in the general framework of Morse Theory, where the fundamental object is the so-called Witten Laplacian on $k$-forms \cite{milnor1963morse, witten1982supersymmetry}.  These links have been exploited in the physics literature to obtain diffusion dynamics as microscopic processes corresponding to PDEs in supersymmetric quantum mechanics \cite{tanase-nicola_metastable_2004}.   Incidentally, such diffusion dynamics have been noted to concentrate on transition pathways; \citep{tanase-nicola_metastable_2004} note in particular that pathway concentration can occur on a similar timescale to that of the fast convergence of overdamped Langevin dynamics in unimodal targets. It is this key property that we intend to exploit in our proposed method, which to the best of our knowledge, have not been fully explored in the sampling literature.

\section{The Witten PDE on 1-forms}\label{sec:witten}
 
Below we provide a brief description of the Witten Laplacian on 1-forms that underpin our proposed sampling method, and establish some new properties of the Witten PDE on 1-forms that are relevant to sampling.  We refer to \cite{tanase-nicola_metastable_2004} for a more detailed discussion and extensions to Witten Laplacians on $k$-forms.  

Consider the pair SDE-ODE system for $X_0, Y_0 \in \mathbb{R}^d$,  
\begin{align}
    \label{eq:lang}
    dX_t &= -\nabla V(X_t)dt  + \sqrt{2 \beta^{-1}}dW_t, \\
    \label{eq:ylang}
    dY_t &= -\nabla^2 V(X_t) Y_t dt,  
\end{align}
The joint density of $(X_t,Y_t)$, which we denote by $\tilde{\kappa}_t(x,y)$ satisfies  
\begin{align}
\nonumber 
    \partial_t \tilde{\kappa}_t(x,y) &= \nabla_x \cdot (\tilde{\kappa}_t(x,y) \nabla V(x)) + \beta^{-1}\Delta_x \tilde{\kappa}_t(x,y) + \nabla_y \cdot (\tilde{\kappa}_t(x,y) \nabla^2 V(x)y ), \\
    \label{eq:jointdenspde}
    &= \mathcal{L}^\ast \tilde{\kappa}_t(x,y) + \nabla_y \cdot (\tilde{\kappa}_t(x,y) \nabla^2 V(x)y ). 
\end{align}
where $\mathcal{L}^\ast$ is the adjoint of the generator $\mathcal{L}$. 
The marginal density $\int \tilde{\kappa}_t(x,y)dy$ evolves according to \eqref{eq:fokkerplanck} and the average ${\bf \Phi}_t(x) := \int y \, \tilde{\kappa}_t(x,y) dy$ evolves according to the so-called \textit{Witten PDE on 1-Forms}, 
\begin{align}
\label{eq:wittennonhermit}
    \partial_t {\bf \Phi}_t(x) = \mathcal{L}^\ast {\bf \Phi}_t(x) - \nabla^2 V(x) {\bf \Phi}_t(x) =: H_W^\ast {\bf \Phi}_t (x) ,
\end{align}
where $\mathcal{L}^\ast$ is understood to act componentwise on the vector field ${\bf \Phi}_t(x): \mathbb{R}^d \rightarrow \mathbb{R}^d$  and we refer to $H_W^\ast$ as the Witten operator.  Qualitative descriptions of solutions of \eqref{eq:wittennonhermit} can be found in the physics literature, see e.g. \cite{tanase-nicola_metastable_2004}. Additionally, one can consider the so-called ground state transformation of $H_W$ to yield an operator $\mathcal{H}_W^\ast$ that is self-adjoint in $L^2(\mathbb{R}^d)$, also known as the Hamiltonian of Supersymmetric Quantum Mechanics \cite{cooper1995supersymmetry}.   As noted in \cite[Section 4]{tanase-nicola_metastable_2004}, the dominant eigenfunctions of $\mathcal{H}_W^\ast$ instead have Gaussian-like concentration on index-1 saddle points of $V$.  This viewpoint has been exploited to construct optimisation and index-1 saddle point search methods \cite{Lelievre2024, Journel2023SwitchedDiffusion}. 
Conversely, as observed in \cite[Section 4]{tanase-nicola_metastable_2004}, ${\bf \Phi}_t(x)$ relaxes onto transition pathways between modes on a timescale similar to that of interbasin relaxation time of Langevin dynamics.    We formalise this observation  in the next proposition, by connecting results from transition path theory, potential theory and metastability analysis \cite{bovier_metastability_2005, Bovier2004, Vanden-Eijnden2006}. Its proof (and further assumptions) can be found in Appendix~\ref{app:proofwittenrelax}.  Before presenting this we state the main assumption needed for these results to hold. 
\begin{assumption}
    \label{ass:confineV} Suppose that $V \in C^3(\mathbb{R}^d)$ and $V(x): \mathbb{R}^d \rightarrow \mathbb{R}$.  Additionally, 
    \begin{enumerate}
        %\item $||\nabla^2 V(x)|| \leq C(1 + ||\nabla V(x)||^2)^{s/2}$ for $s < 4/3$
        \item $|\nabla V(x)| \rightarrow \infty$ as $|x| \rightarrow \infty$,
        \item $|\nabla V(x)| - 2\Delta V(x) \rightarrow \infty$ as $|x| \rightarrow \infty$
    \end{enumerate}
  
\end{assumption}
Assumption~\ref{ass:confineV} ensures that $\mathcal{L}$ has a discrete, real-valued spectrum (see e.g. \cite{bovier_metastability_2005}) (and due to the so-called ground state transform the same is true for $\mathcal{L}$), which will be fundamental in the results of this section.  Throughout, we use $\{\lambda_k\}_{k=0, 1,2, \dots}$ to refer to the eigenvalues of $\mathcal{L}$ with $0 = \lambda_0 < \lambda_ 1 \leq \lambda_2 \dots$.  We use $\psi_k^L, \psi_k^R$ to denote the $k$th eigenfunctions of $\mathcal{L}^\ast$ and $\mathcal{L}$ respectively; likewise $\xi^L_k, \xi_k^R$ for $H_W^\ast$ and $H_W$ respectively.  For further details on spectral properties of $\mathcal{L}$ and Schrodinger operators, refer to \cite{pavliotis2014stochastic}.    As is shown in Lemma~\ref{lem:eigpairing}, due to an elegant pairing between $H_W^\ast$ and $\mathcal{L}$, $H_W$ has spectrum  given by the same set of eigenvalues, $\{\lambda_k\}_{k = 1, 2, 3, \dots}$.  We emphasise there that the eigenvalue $\lambda_0 = 0$ is not part of the spectrum of $H_W^\ast$.  This will be crucial in explaining why \eqref{eq:wittennonhermit} possesses the property of fast relaxation onto transition pathways.   Finally, under Assumption~\ref{ass:confineV}, \eqref{eq:wittennonhermit} is well-posed since $H_W^\ast$ generates a strongly continuous contraction semigroup (using techniques in Sections 3.2 and 14.3–14.5 of \cite{helffer2005hypoelliptic}) and hence admits a unique global mild solution in $L^2(\pi^{-1})$. 

In the below proposition, we use estimates from \cite{Bovier2004, bovier_metastability_2005} to formalise the statement that the first eigenfunction of $H_W^\ast$ concentrates on transition paths between modes.  We rely on known properties of the so-called reaction current, a vector field that describes the flow of trajectories in a potential with metastable states \cite{Vanden-Eijnden2006}, and connect these to the first eigenfunction of $H_W^\ast$.   To the best of our knowledge, such a statement is not available in the literature, although it is often described qualitatively in the physics literature \cite{tanase-nicola_metastable_2004}.  We focus on the case of 2 metastable states (i.e. 2 modes) for the sake of demonstration.  Much of the same machinery can be utilised to characterise the $K > 2$ metastable state case, although one must also account for additional transition structures (such as loop currents, arising from the pairing of 1-form and 2-form eigenfunctions, as described in \cite[Section 4.4]{tanase-nicola_metastable_2004}).  In this case, the global transition structure of interest is described by a (weighted) linear combination of eigenfunctions with eigenvalues below the spectral gap. 

\begin{proposition}
    \label{prop:wittenrelax}
     Suppose we have Assumptions~\ref{ass:confineV} and \ref{ass:minsadV} and a potential $V$ with two local minima (metastable states). Denote by $A$ and $B$ the metastable states and $J_{AB}(x)$ a vector field denoting the `reaction current' between $A$ and $B$ (see Appendix~\ref{app:proofwittenrelax} for further details).  
   
     Then there exists a $\delta > 0$ for large enough $\beta$ such that 
     \begin{align*}
         %|| {\bf \Phi}_t(x) - J_{AB}(x)||_{L^2(\pi^{-1})} \leq C \beta e^{-\delta \beta }
          || \bar{J}_{AB}(x) - \bar{\xi}_1^L ||_{L^2(\pi^{-1})} \leq C \beta e^{-\delta \beta },
     \end{align*}
     where $\bar{J}_{AB}(x)$ denotes the unit normalised current and likewise $\bar{\xi}_1^L$ is the unit normalised first eigenfunction of $H_W^\ast$, as discussed in Lemma~\ref{lem:eigpairing}. 
\end{proposition}
The next proposition shows that the solution of \eqref{eq:wittennonhermit} relaxes onto the dominant eigenfunction $\xi_1^L$ of $H_W^\ast$, which itself is close to the reaction current $J_{AB}$.  In particular, it characterises the rate at which this occurs  
and compares it to the same for the usual Fokker-Planck dynamics, demonstrating why fast relaxation occurs for the Witten PDE on 1-forms.  Its proof can be found in Appendix~\ref{app:proofwittenrelaxspeed}. 

\begin{proposition}
    \label{prop:wittenrelaxspeed}
    Assume the conditions of Proposition~\ref{prop:wittenrelax} and assume that $\rho_0 \in L^2(\pi^{-1})$ and ${\bf \Phi}_0(x) \in L^2(\pi^{-1})$ and takes the form ${\bf \Phi}_0 = \pi \nabla f_0$ for some function $f_0$.  Then 
    \begin{align}
        \label{eq:phiconv}
          \norm{\frac{ {\bf \Phi}_t(x)}{||{\bf \Phi}_t ||_{L^2(\pi^{-1})}} - C_1 \xi_1^L(x)}_{L^2(\pi^{-1})} &\leq C_2 e^{-(\lambda_2 - \lambda_1) t}, \\
          \label{eq:rhoconv}
          \norm{\frac{ \rho_t(x)}{||\rho_t ||_{L^2(\pi^{-1})}} - C_3 \psi_0^L(x)}_{L^2(\pi^{-1})} &\leq C_4 e^{-\lambda_1 t},
    \end{align}
    where $C_1, C_2, C_3, C_4$ are positive scalar constants potentially time dependent.  Note that $\{\lambda_k \}_{k=1,2,\dots}$ depend on $\beta$.
\end{proposition}

 Proposition~\ref{prop:wittenrelaxspeed} shows that the solution of \eqref{eq:wittennonhermit} relaxes onto its dominant eigenfunction, which was shown to be proportional to $J_{AB}$ in Proposition~\ref{prop:wittenrelax}, exponentially at rate $\lambda_2 - \lambda_1$.  Recall that when $V$ has two metastable states or modes, $\lambda_2 \gg \lambda_1$ with $\lambda_1 \approx 0$, so that the exponential convergence rate in \eqref{eq:phiconv} can be considerably larger than that in \eqref{eq:rhoconv}, i.e. for Fokker-Planck dynamics.

\begin{figure}[t]
    \centering

    \begin{subfigure}{0.45\textwidth}
        \centering
        \includegraphics[width=\linewidth]{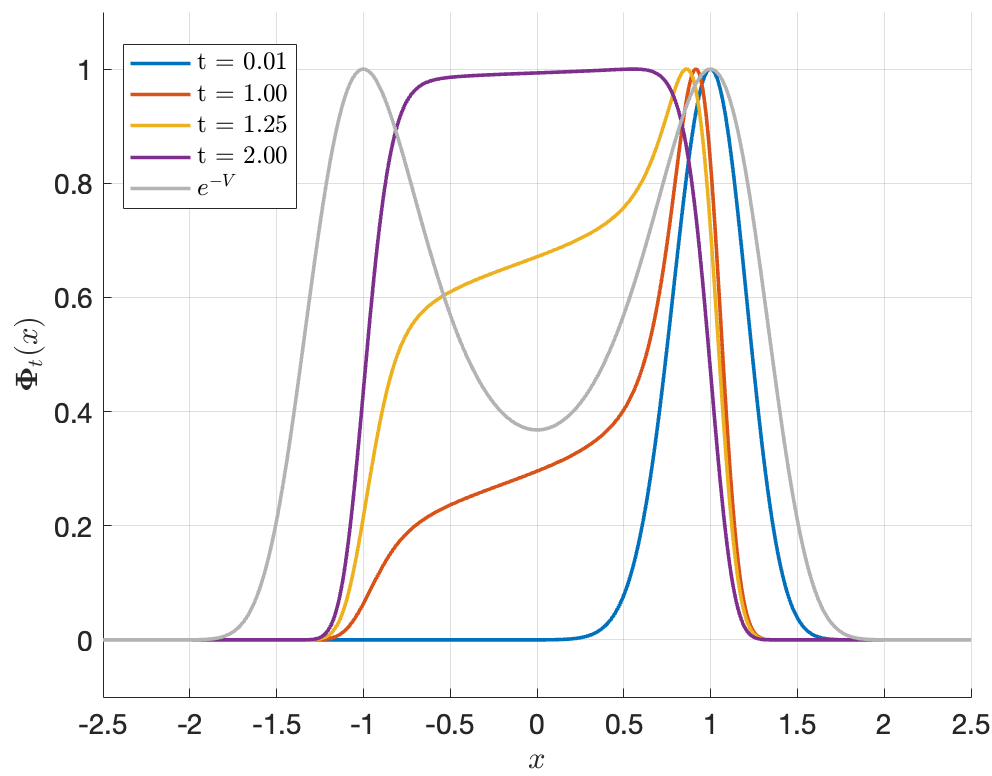}
        \caption{}
        \label{fig:1ddw_witten}
    \end{subfigure}
    \hfill
    \begin{subfigure}{0.45\textwidth}
        \centering
        \includegraphics[width=\linewidth]{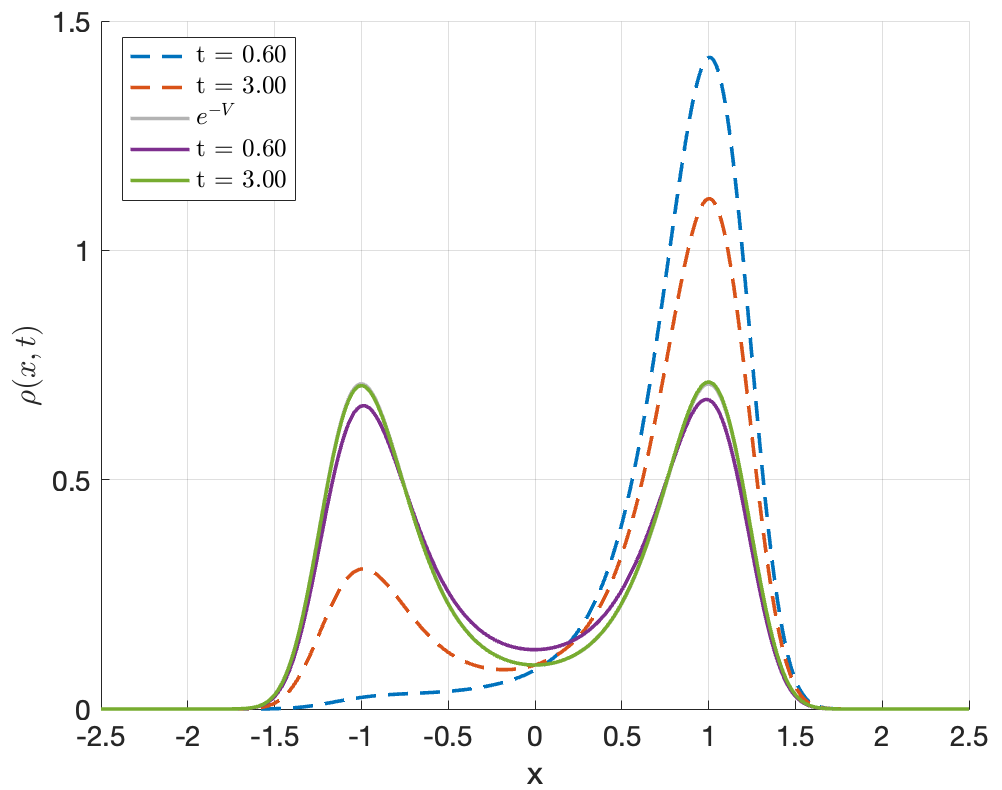}
        \caption{}
        \label{fig:1ddw_fokker}
    \end{subfigure}

    \caption{(a) Solution of \eqref{eq:wittennonhermit} at various times for $V(x) =  (1 - x^2)^2$, normalised to have maximum 1 for plotting purposes; (b) Solution of Fokker Planck \eqref{eq:fokkerplanck} with intial condition in right mode (dashed lines) and in transition path (solid lines).  A Crank-Nicolson finite difference scheme is used for both PDEs.}
    \label{fig:1ddw}
\end{figure}

As a demonstration of the results in Proposition~\ref{prop:wittenrelax} and \ref{prop:wittenrelaxspeed}, consider the standard 1D double well potential, $V(x) = (1-x^2)^2$. Figure~\ref{fig:1ddw_witten} shows the evolution of \eqref{eq:wittennonhermit} when initialised with a Gaussian centered at $x=1$, noting that in 1D, ${\bf \Phi}_t(x)$ is a scalar form.  The solution converges to a (mollified) uniform on $[-1, 1]$, the path between two modes/metastable sets and zero everywhere else (purple line).  Relaxation occurs by around $t = 2$. Compare this to the Fokker-Planck dynamics in Figure~\ref{fig:1ddw_fokker} initialised by the same Gaussian centered at $x=1$, where even by $t=3$ there is low density in the support of the left mode.   In the case of $K > 2$ metastable states, we hypothesise that \eqref{eq:wittennonhermit} experiences rapid concentration onto a weighted linear combination of transition paths and/or loops (see for example Figure \ref{fig:plotgramhist}(left)), which can again be significantly faster than Fokker-Planck dynamics when $\lambda_K - \lambda_{K-1} \gg \lambda_1$.

It would appear natural that the diffusion dynamics  \eqref{eq:lang}-\eqref{eq:ylang} provide a direct route to particle based simulation of \eqref{eq:wittennonhermit}.  However, particles evolving according to \eqref{eq:lang}-\eqref{eq:ylang} have the issue that they rarely visit unstable regions but then have excessive $Y$ values if they do.  This makes simulation cumbersome and computationally expensive, retaining many of the issues of classical overdamped Langevin dynamics.  To combat this issue, \cite{tanase-nicola_metastable_2004} introduced unit-normalised tangent direction dynamics, see \cite[Section 6]{tanase-nicola_metastable_2004}, whereby \eqref{eq:ylang} is replaced by 
\begin{align}
    \label{eq:unitnormUode}
    dU_t %&=  -\nabla^2V(X_t)U_t dt + U_t U_t^\top \nabla^2 V(X_t) U_t dt, \\
   & = -( I - U_t U_t^\top )\nabla^2 V(X_t) U_t dt, 
    % & = -( \nabla^2 V(X_t) - U_t^\top \nabla^2 V(X_t) U_t I ) U_t dt, 
\end{align}
where the second term in the bracket preserves unit norm and so $U_t \in S^{d-1}$, the hypersphere in $\mathbb{R}^d$. However, $\kappa_t(x, u)$ the joint density of $(X_t, U_t)$,  no longer evolves according to \eqref{eq:jointdenspde}, and therefore the partial average no longer satisfies \eqref{eq:wittennonhermit};  \cite{tanase-nicola_metastable_2004} introduce an additional reaction term to resolve this, leading to the unnormalised joint density dynamics 
\begin{equation}
  \label{eq:unnormjointkappa}
    \begin{aligned}
      \partial_t \kappa_t(x,u) = \mathcal{L}^\ast \kappa_t(x,u) + \nabla_u \cdot ((I - uu^\top)\nabla^2V(x)u \kappa_t(x,u) )  - f(u,x)\kappa_t(x,u),  
    \end{aligned}
\end{equation}
where $f(u,x):= \frac{u^\top \nabla^2 V(x) u}{u^\top u}$.  See Appendix~\ref{app:derivjoint} for further details where it is also shown that $\int_{S^{d-1}} u \, \kappa_t(x,u) du$ satisfies the Witten PDE on 1-forms \eqref{eq:wittennonhermit}. The PDE \eqref{eq:unnormjointkappa} has an advection-diffusion-reaction structure reminiscient of recently proposed Wasserstein-Fisher-Rao gradient flows for sampling \cite{gallouet2017jko, Lu2019, crucipathi2025}, which have theoretical convergence rates that exceed those of overdamped Langevin.  Next we utilise \eqref{eq:unnormjointkappa} to construct improved sampling algorithms.

\section{Transition path informed sampling (TPIS)}
\label{sec:propalg}
Here we explore how particle approximations suited to solving \eqref{eq:wittennonhermit} can be utilised to reduce convergence time of simple overdamped Langevin sampling methods such as Unadjusted Langevin (ULA).  In high dimensions in particular, ULA can be slow to converge to $\pi$ when $V$ is multi-modal and the initial distribution is supported in regions of low probability of $\pi$.  On the other hand, as Propositions~\ref{prop:wittenrelax} and \ref{prop:wittenrelaxspeed} show, Witten PDEs on 1-forms have the desirable property of fast relaxation onto transition paths.  Efficient particle approximations of \eqref{eq:wittennonhermit} and \eqref{eq:unnormjointkappa} have the potential to improve mixing by yielding initial distributions that minimise reliance on rare diffusion based transitions between high energy barriers for convergence.   Although Propositions~\ref{prop:wittenrelax} and \ref{prop:wittenrelaxspeed} characterise this from a spectral point of view, it can also be understood intuitively where the Hessian based reweighting term $f(u,x) \kappa_t(x,u)$ in \eqref{eq:unnormjointkappa} promotes particles in unstable regions near index-1 saddles, thereby improving exploration.  

To further motivate this idea, consider Figure~\ref{fig:1ddw_fokker}, which demonstrates the impact of initialisation on convergence speed of \eqref{eq:fokkerplanck} in the 1D double well potential example.  When initialised with the same Gaussian centred at $x = 1$ as in (a), convergence is much slower (dashed lines) than when initialising using the solution of \eqref{eq:wittennonhermit} at $t=2$ where convergence is achieved at $t = 0.6$.  We note that adapting these ideas to the more general setting requires care, particularly as ${\bf \Phi}_t(x)$ does not coincide with a probability density.

\subsection{Particle based approximation of \eqref{eq:unnormjointkappa}}
\label{sec:partkappa}
There exists a wide variety of methods to numerically approximate advection-diffusion-reaction PDEs via particle methods.  As \eqref{eq:unnormjointkappa} involves sums of operators, it naturally lends itself to  approximation via operator splitting methods.  Operator splitting refers to solution methods where each operator is solved separately and with many possibilities for the ordering of the operators.  It is well-known that operator order and the nature of the splitting scheme can impact the approximation quality of the scheme \cite{Hundsdorfer2003}. In the below we describe two approaches, TPIS-FK and TPIS-E, both of which yield importance sampling type schemes.   The TPIS-E separately evaluates the three components of \eqref{eq:unnormjointkappa}: the direction-alignment operator $\mathcal L_3$, the reaction operator $-f$, which selects particles according to directional curvature, and the transport-diffusion operator $\mathcal{L}^*$. By contrast, TPIS-FK groups these effects into a single step of the splitting scheme by making use of the Feynman-Kac representation, and then performs normalisation in a separate step.  As both of these schemes involve a sequential splitting of linear operators, under mild conditions, both converge to \eqref{eq:unnormjointkappa} at rate $O(\Delta t)$ \cite{Hundsdorfer2003}.  There are indeed several other splitting schemes that could be considered; we leave a detailed systematic study of this aspect to future work.   

\paragraph{Feynman-Kac approach (TPIS-FK)}  Consider the time evolution of $\kappa_t(x,u)$ in \eqref{eq:unnormjointkappa} as
\begin{align*}
    %\partial_t \kappa_t(z) &=  \\
    \partial_t \kappa_t(x,u) &= \mathcal{L}_1 \kappa_t(x,u) + \mathcal{L}_2 \kappa_t(x,u),
\end{align*}
where $\mathcal{L}_1 \kappa_t(x,u):= \mathcal{L}^\ast \kappa_t(x,u) + \nabla_u \cdot (\nabla^2V(x) u \kappa_t(x,u)) - f(u,x) \kappa_t(z)$  and $\mathcal{L}_2 \kappa_t(x,u) := -\nabla_u \cdot (u u^\top \nabla^2 V(x) u \kappa_t(x,u))$.  Now consider a time discretisation of $[0,T]$, $0= t_1 < t_2, \dots, t_{n-1}< t_n = T$ with $t_{j} - t_{j-1} =\Delta t$ for all $j = 1, 2, \dots, n$\footnote{All the ideas here work with variable step sizes $t_{n} - t_{n-1} =\Delta t_n$}.  Denote by $\widehat{\kappa}_j$ an approximation to $\kappa_{t}$ at $t = n\Delta t$.  This scheme involves the following sequential splitting using the fact that $\mathcal{L}_1$ and $\mathcal{L}_2$ are linear operators,  
\begin{align}
    \label{eq:seqsp1}
    \widehat{\kappa}_{n/2} &= e^{\Delta t\mathcal{L}_1}\kappa_{n-1}, \\
    \label{eq:seqsp2}
    \widehat{\kappa}_n &= e^{\Delta t \mathcal{L}_2}  \widehat{\kappa}_{n/2}.
\end{align}
The first step of the scheme \eqref{eq:seqsp1} yielding $\widehat{\kappa}_{n/2}$ can be evaluated using the Feynman-Kac representation in terms of an expectation for any bounded measurable function $\varphi$ 
\begin{align*}
       \mathbb{E}[\varphi(x, u)] = \mathbb{E} \left[ \varphi(X_{t_n}, U_{t_n}) \exp \left( -\int_{t_{n-1}}^{t_n} f(X_s, U_s)ds \right)   \right] ,
\end{align*}
with $X_s, U_s$ evolving according to \eqref{eq:lang} and \eqref{eq:ylang} respectively, with a slight abuse of notation here.  Numerically, this is easily evaluated using an Euler scheme for both \eqref{eq:lang} and \eqref{eq:ylang}.  This formulation lends itself to approximation via importance sampling, where $\exp \left( -\int_{t_{j-1}}^{t_n} f(X_s, U_s)ds \right)$ acts as an importance weight, 
\begin{align*}
     \mathbb{E} \left[ \varphi(X_{t_n}, U_{t_n}) \exp \left( -\int_{t_{n-1}}^{t_n} f(X_s, U_s)ds \right)   \right] \approx \frac{1}{N} \sum_{i=1}^N  \varphi(X_{t_n}^i, U_{t_n}^i)\exp \left( -\int_{t_{j-1}}^{t_n} f(X_s^i, U_s^i)ds \right).
\end{align*}
This weight can be easily evaluated by noticing that 
\begin{align*}
   \frac{1}{2}d \log (U_s^\top U_s) = \frac{U_s^\top dU_s}{U_s^\top U_s} = -\frac{U_s^\top \nabla^2V(X_s) U_s }{U_s^\top U_s} ds = -f(X_s, U_s) ds, 
\end{align*}
so long as $U_t \neq 0$.  Integrating both sides and taking exponential yields
\begin{align*}
   \left(\frac{U_{t_n}^\top U_{t_n}}{U_{t_{n-1}}^\top U_{t_{n-1}}} \right)^{1/2}  =  \frac{||U_{t_n}||}{||U_{t_{n-1}}||}= \exp\left(-\int_{t_{n-1}}^{t_n} f(X_s, U_s)ds \right), 
\end{align*}
where $||\cdot||$ is the Euclidean 2-norm.  This yields an easy to evaluate importance weight that avoids approximating time integrals.

The second step \eqref{eq:seqsp2} corresponds to unit normalisation as shown in Appendix~\ref{app:unitnorm}, and is therefore easily approximated in a particle based setting. When applied in an iterative fashion, $||U_{t_{n-1}}|| = 1$ so that the weight simplifies to $||U_{t_n}||$.  This yields the same algorithm which was derived from a slightly different perspective in \cite{Lelievre2024}.  The method of  \cite{Lelievre2024} involves a combination of algorithms (SSPD and dimer method) for the purposes of identifying index-1 saddle points.  Our focus here is on sampling from a target distribution, and the Witten PDE on 1-forms is solved because it concentrates on transition pathways (in fact, a transformation of the Witten PDE solution concentrates on index-1 saddle points, which is rather the focus of  \cite{Lelievre2024}).

\paragraph{Exponential weight approximation (TPIS-E)} An equally valid splitting approach instead views the evolution \eqref{eq:unnormjointkappa} via a sum of three operators, 
\begin{align}
    \label{eq:unormpdeexpsplit}
    \partial_t \kappa_t = \mathcal{L}^\ast \kappa_t +  \mathcal{L}_3 \kappa_t  - f(u,x) \kappa_t,
\end{align}
with %$\mathcal{T} \kappa_t = \nabla_u \cdot ((\nabla^2V(x) - u^\top\nabla^2V(x)u)u \kappa_t(x,u) )$.  
$\mathcal{L}_3 \kappa_t = \nabla_u \cdot ((I - uu^\top)\nabla^2V(x)u \kappa_t(x,u) )$, with the sequential splitting scheme now of the form
\begin{align}
    \label{eq:expseqsp3} 
    \widehat{\kappa}_{n/3} &= e^{\Delta t \mathcal{L}_3}\widehat{\kappa}_{n-1},  \\
    \label{eq:expseqsp2}
    \widehat{\kappa}_{2n/3} &= e^{-\Delta t f}  \widehat{\kappa}_{n/3}, \\
    \label{eq:expseqsp1}
    \widehat{\kappa}_{n} &= e^{\Delta t\mathcal{L}^\ast}\widehat{\kappa}_{2n/3},
\end{align}
where in \eqref{eq:expseqsp1} and \eqref{eq:expseqsp3} we use the operator exponential and in \eqref{eq:expseqsp2} it is the usual exponential function.  Unlike the previous scheme, the weight for the $i$th particle can be evaluated directly as
\begin{align}   
    \label{eq:weightexp}
    \exp(-\Delta t \, U_{n/3}^i \nabla^2 V(X_{n-1}^i) U_{n/3}^i),
\end{align}
which uses the most up to date values of $X^i, U^i$.  Under a fully explicit scheme, \eqref{eq:expseqsp3} only modifies $U$ as it is evaluated by solving the ODE \eqref{eq:unitnormUode} for all $N$ particles independently, hence \eqref{eq:weightexp} uses $\{X^i_{n-1}\}_{i=1\dots N}$ rather than $\{X_{n/3}^i\}$.  When evaluating the weight, one can re-use the Hessian from the previous iteration, so that it introduces no additional expense. As we will show in Section \ref{sec:numerics},one can adopt different step sizes in each of \eqref{eq:expseqsp3}-\eqref{eq:expseqsp1}, which can be advantageous in the case of multiple reaction pathways.

\begin{figure}[ht]
\begin{center}
    \includegraphics[width=1\linewidth]{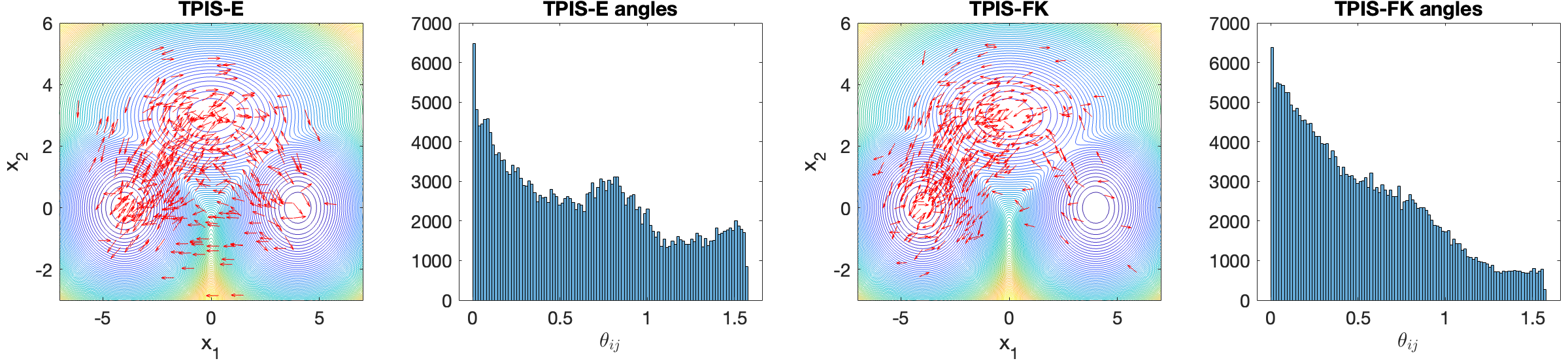}
\caption{Snapshot in time of the TPIS methods for a 2D Gaussian mixture target.  The $U_n^i$ vectors are shown in red and the histogram of angles calculated using \eqref{eq:anglecalc}. First two plots from the left are for TPIS-E and remaining for TPIS-FK.  Notice that there are 3 transition pathways and the peaks at $\theta > 0$ in the histogram indicate separation between modes. We expect to see 3 peaks excluding at $\theta = 0$ in the case of 3 reaction pathways, which is broadly visible in the case of TPIS-E, but to a lesser extend in TPIS-FK where there is stronger concentration on a single transition path.}
\label{fig:plotgramhist}
\end{center}
\end{figure}

\subsection{Sampling construction}

The particle schemes from the previous section can be used to approximate a variety of expectations as is classic in Monte Carlo sampling, e.g. $\int_{S^{d-1}} u \, \kappa_t(x,u) du$, the solution of \eqref{eq:wittennonhermit}.  Here we are interested in sampling from $\pi$ and propose to instead consider the position marginal density $\mu_t := \int_{S^{d-1}} \kappa_t(x,u) du$, which evolves according to 
\begin{align}
    \label{eq:margwitt}
    \partial_t \mu_t(x) = \mathcal{L}^\ast \mu_t(x)  - \int_{S^{d-1}} f(u,x) \, \kappa_t(x,u) du, 
\end{align}
as derived in Appendix~\ref{app:derivmarginal}.  As also shown there, the unit normalised dynamics yielding \eqref{eq:unnormjointkappa} are critical, as the position marginal $\int \tilde{\kappa}_t(x,y) dy$ from \eqref{eq:jointdenspde} evolves according to the usual Fokker-Planck equation.  We propose a simple sampling procedure whereby one approximates $\mu_t$ for $t \in [0, \gamma]$, an exploration phase.  The motivation here is that the birth-death component $f(u,x)\kappa_t(x,u)$ in \eqref{eq:unnormjointkappa} encourages the birth of particles in regions where ${\bf \Phi}_t$ is non-negligible, which in turn corresponds to transition pathways as demonstrated in Section~\ref{sec:witten}.    
The solution $\mu_\gamma$ is then used as an initialisation of \eqref{eq:fokkerplanck}.  The idea is to use the strength of Witten PDE type dynamics to move particles onto transition paths, and then to rely on efficient overdamped Langevin  for sampling within unimodal basins. 

As demonstrated in Proposition~\ref{prop:wittenrelaxspeed}, solutions of \eqref{eq:wittennonhermit} concentrate on transition pathways at similar time-scales as interbasin relaxation in overdamped Langevin dynamics, before decaying to the zero field.  A defining characteristic of this relaxation, as shown in Figure \ref{fig:plotgramhist}, is direction alignment of regions of the $U$ vector field with non-zero magnitude.  With an $N$-particle approximation to $\kappa_t$ using either TPIS-E or TPIS-FK as in Section \ref{sec:partkappa}, we have an approximation to the vector field ${\bf \Phi}_t(x)$ as  
\begin{align*}
    {\bf \Phi}_t(x) \approx \sum_{i=1}^N U_{t_n}^i \delta_{X_{t_n}^i, U_{t_n}^i}(x,U_{t_n}^i), \quad X_{t_n}^i, U_{t_n}^i \sim \kappa_{t_n}(x,u),
\end{align*}
so that $\{U_{t_n}^i\}_{i=1,2, \dots, N}$ provides a local approximation to ${\bf \Phi}_{t_n}(x)$ at $x \in \{X_{t_n}^i\}_{i = 1, 2, \dots N}$.  A simple way to measure alignment is via the empirical distribution of pairwise angles between $U_{t_n}^i$ and $U_{t_n}^k$, using the dot product, 
\begin{align}
    \label{eq:anglecalc}
    \theta_{ik}(t_n) = \cos^{-1} ((U_{t_n}^i)^\top  U_{t_n}^k),
\end{align}
yielding $N^2$ angles. Its distribution gives a qualitative indicator of relaxation onto transition paths; as shown in Figure \ref{fig:plotgramhist}, a peak at zero indicates strong alignment (nearly parallel directions) and further peaks at higher values indicate clusters, each aligned in different directions. In the case of large $N$, it is recommended to evaluate $\theta$ on a subsample of $\{Y_{t_n}^i\}_{i=1,2, \dots, M}$ with $M \ll N$ and at every $n_\theta$th iteration to reduce computational overhead.  The proposed method, named TPIS, is described in Algorithm~\ref{alg:wittensampling} (TPIS-FK) and Algorithm~ \ref{alg:wittensamplingexpweigh} (TPIS-E).   

At the discrete time level, the two algorithms are expected to produce different results. In the TPIS-E, particles that have directions (loosely, $Y_n^i$) aligned with unstable directions of the Hessian are promoted whereas in TPIS-FK, particles with the largest norm are promoted, thereby leading to a tendency to for one pathway to dominate quickly (as we see in Figure \ref{fig:plotgramhist}).  The key point is that in TPIS-E, the operator $\mathcal{L}_3$ is evaluated before the reaction term, with the result that direction information is supplied more directly to the weights.  To see why, compare lines 6 of Algorithm~\ref{alg:wittensampling} and \ref{alg:wittensamplingexpweigh} (dropping dependence on $i$ for convenience) where the weights are $Y_n^\top Y_n$ vs $e^{\Delta t Y_n^\top \nabla^2 V(X_{n-1}) Y_n}$ for TPIS-FK and TPIS-E respectively.  This aids in allowing competing transition pathways to remain represented for longer in the TPIS-E.

Finally, in the TPIS-E we introduce differing step sizes for the reaction term compared to the transport-diffusion terms (see $\Delta t_1, \Delta t_2$ in Algorithm \ref{alg:wittensamplingexpweigh}).  Formally, this yields in the limit $\Delta t_1 \rightarrow 0$, 
\begin{align*}
    \partial \kappa_t = (\mathcal{L}^\ast + \mathcal{L}_3) \kappa_t - rf(u,x)\kappa_t ,
\end{align*}
when we adopt the choice $\Delta t_2 = r\Delta t_1, \enskip r > 0$. This form of modified dynamics appears in many systems with advection-reaction-diffusion PDEs, where a factor is introduced to increase the contribution of reaction terms over transport terms (and vice versa), see e.g. \cite{liero2025evolution}.  From an algorithmic point of view, this term plays the role of an additional tempering term to mitigate weight collapse for finite $N$ sample sizes.

\paragraph{Bias} It is well-known that Euler-Maruyama approximation of \eqref{eq:old} induces a time-discretisation bias that persist even when using a large number of particles. This bias can be cheaply removed using unbiased sampling methods such as Metropolis-Hastings steps, as in Metropolis Adjusted Langevin Algorithm (MALA).  We argue that this should be done at the end of the TPIS run, rather than incorporating additional bias correction steps at every iteration, for the sake of computational efficiency. 

%\vspace{-0.5 cm}
\begin{figure}[ht]
\centering

\begin{minipage}[t]{0.48\textwidth}
\begin{algorithm}[H]
\begin{algorithmic}[1]
% --- FIRST ALGORITHM CONTENT ---
\STATE{\textit{Inputs:} $\Delta t, X_0, Y_0, N, T, \beta$}
\FOR{$n=1,\dots, T$}
    \STATE{$X_{n}^i = X_{n-1}^i - \Delta t \nabla V(X_{n-1}^i) +\sqrt{2 \beta^{-1} \Delta t}\varepsilon_{n}^i \quad \varepsilon_n^i \sim \mathcal{N}(0,1)$}
    \IF{angle distribution not converged}
         \STATE{$Y_{n}^i = Y_{n-1}^i - \Delta t \nabla^2 V(X_{n-1}^i)Y_{n-1}^i$}
         \STATE{$w_n^i = ||Y_n^i||$}
         \STATE{$J \leftarrow \texttt{resample}(w_n)$}
         \STATE{$X_n^i \leftarrow X_n^{J[i]}$}
         \STATE{$Y_n^i \leftarrow Y_n^{J[i]}/w_n^{J[i]}$}
         \STATE{$\theta_{ij} \leftarrow \cos^{-1} ((Y_n^i)^\top Y_n^j)$}
    \ENDIF
\ENDFOR
\STATE{\textit{Output:} $\{X_{T}^i\}_{i=1}^N$}
\end{algorithmic}
\caption{TPIS-FK}\label{alg:wittensampling}
\end{algorithm}
\end{minipage}
\hfill
\begin{minipage}[t]{0.48\textwidth}
\begin{algorithm}[H]
\begin{algorithmic}[1]
% --- SECOND ALGORITHM CONTENT ---
\STATE{\textit{Inputs:} $\Delta t_1, \Delta t_2, X_0, Y_0, N, T, \beta$}
\FOR{$n=1,\dots, T$}
    \IF{angle distribution not converged}
         \STATE{$Y_{n}^i = Y_{n-1}^i - \Delta t_1 \nabla^2 V(X_{n-1}^i)Y_{n-1}^i$}
         \STATE{$Y_n^i \leftarrow Y_n^i/ ||Y_n^i||$}
         \STATE{$w_n^i = e^{-\Delta t_2 ((Y_n^i)^\top \nabla^2 V(X_{n-1}^i)Y_n^i)}$}
         \STATE{$J \leftarrow \texttt{resample}(w_n)$}
         \STATE{$X_n^i \leftarrow X_n^{J[i]}$}
         \STATE{$Y_n^i \leftarrow Y_n^{J[i]}$}
         \STATE{$\theta_{ij} \leftarrow \cos^{-1} ((Y_n^i)^\top Y_n^j)$}
    \ENDIF
    \STATE{$X_{n}^i = X_{n-1}^i - \Delta t_1 \nabla V(X_{n-1}^i) +\sqrt{2 \beta^{-1} \Delta t_1}\varepsilon_{n}^i, \quad \varepsilon_n^i \sim \mathcal{N}(0,1)$}
\ENDFOR
\STATE{\textit{Output:} $\{X_{T}^i\}_{i=1}^N$}
\end{algorithmic}
\caption{TPIS-E}\label{alg:wittensamplingexpweigh}
\end{algorithm}
\end{minipage}

\end{figure}
 %\vspace{-0.5 cm}

\subsection{Computational complexity}
Although \eqref{eq:wittennonhermit} has provably faster relaxation onto dominant eigenfunction than \eqref{eq:fokkerplanck} in continuous time, such improvements in speed may not carry over directly to computationally expensive approximations.  Compared with ULA, TPIS requires the computation of a Hessian vector product. However since Hessian vector products can be computed with the same cost as a gradient evaluation using automatic differentiation, the per iteration cost of the TPIS method is roughly twice that of ULA (this is because a Hessian vector product is just the first order derivative of $\nabla V(x)^\top u$ with respect to $x$). 

\section{Numerical experiments}
\label{sec:numerics}

We now present some proof of concept experiments on synthetic examples before approaching a real problem on atomic configurations from molecular dynamics. We consider two  benchmarks; firstly ULA for its simplicity and underlying similarity to TPIS.  It is used as an $N$-particle method approximating  \eqref{eq:fokkerplanck}, where each particle is independently evolved through an Euler-Maruyama discretisation of \eqref{eq:old}.  As a state of the art method for sampling from challenging targets, we consider Parallel Tempering with HMC for within chain updates (PT-HMC) \cite{neal2011mcmc}.  For comparison with a more standard interacting particle method, we consider Annealed SMC with a linear annealing schedule. 

For sake of comparison, all methods are initialised with the same set of $N$ particles.  As we are interested in cases of weak information on $\pi$, we choose initialisations that a far from regions of high probability under $\pi$.  Although gradients can be evaluated via automatic differentiation, we rely on analytic gradient formulas as they are easily evaluated and reduce an additional source of computational overhead.  Full details of experimental implementation can be found in Appendix~\ref{app:expdeets}.

\subsection{Synthetic Targets}

Here we consider a range of targets, namely the 2D Gaussian mixture with 4 components, 2D multi-modal quartic with entropic barriers and 20D Gaussian mixture with 3 components as a representative high dimensional problem.  Further details of these can be found in Appendix~\ref{app:desctargets}.  These targets are chosen for their complex geometry consisting of multiple energetic and/or entropic barriers that are still amenable to exact sampling so that the performance of each method can be evaluated.  In all experiments, we choose $N = 1000$ and report an average over 30 independent runs with different initialisations.   

\begin{figure}
\begin{center}
    \includegraphics[width=0.8\linewidth]{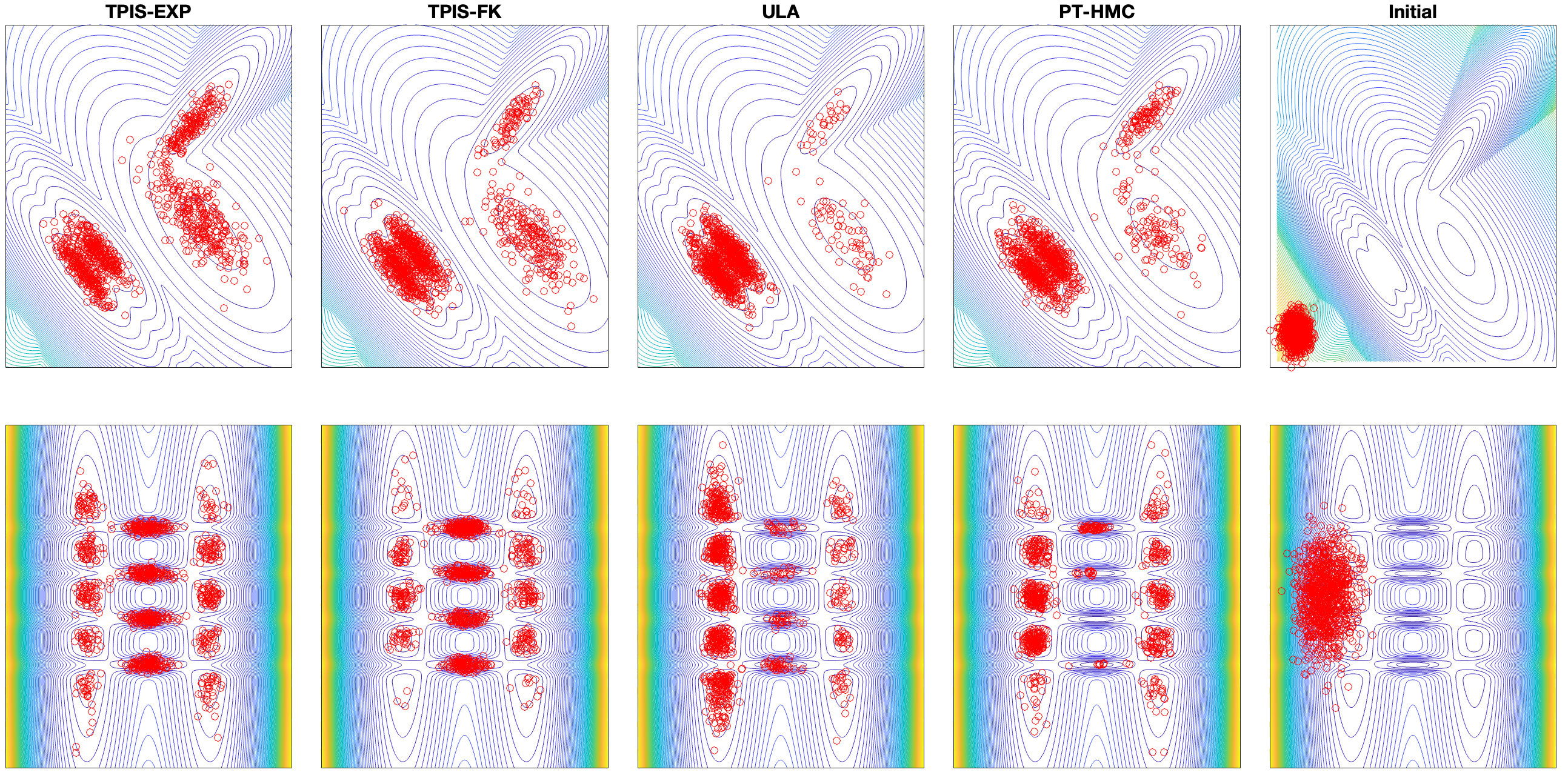}
\caption{Generated samples ($N = 1000)$ for 2D targets across methods from left to right: TPIS-E, TPIS-FK, ULA, PT-HMC.  The initial distribution is shown in the rightmost column. }
\label{fig:Samples2D}
\end{center}
\end{figure}

\begin{figure}
\begin{center}
    \includegraphics[width=1\linewidth]{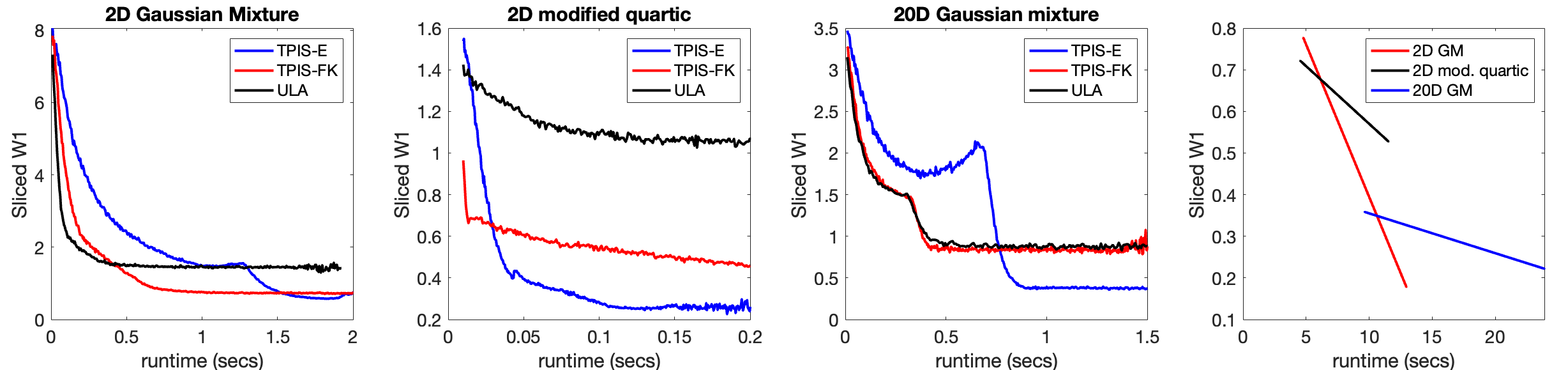}
\caption{Summary of average Sliced Wasserstein-1 (Sliced W1) distance against runtime across methods and experiments, from left to right: 2D Gaussian mixture, 2D modified quartic, 20D Gaussian mixture.  The rightmost plot shows sliced W1 vs runtime for PT-HMC across the three synthetic targets (line of best fit).  Variations in runtime are induced by using different outer loop iteration lengths and initialisations.}
\label{fig:SliceW1}
\end{center}
\end{figure}

Overall, the TPIS-E method yields similar performance in terms of sliced Wasserstein-1 distance to a state-of-the-art method (PT-HMC) but with considerably lower runtimes, see Figure~\ref{fig:SliceW1}.  Comparable sample quality is achieved with TPIS-E at roughly 10\% -50\% of the cost of PT-HMC across all experiments.  Runtime for the TPIS methods includes both the exploration and pure Langevin sampling phases.  The TPIS-E in particular yields improved sample quality for the same runtime over both $N$-chain ULA and annealed SMC (see Appendix \ref{app:asmcres} for results).  We attribute the improved performance over simple annealing to the use of curvature information in the weights.  This biases particles towards transition pathways, so that mixing is heavily promoted, rather than relying on random diffusion with increased temperatures which would be the fundamental mechanism behind annealing.  We note however that more advanced annealing strategies such as \cite{Syed2026OptimizedASMC} may yield improved results.  
 TPIS-FK is computationally cheaper as it requires only one Hessian vector product per iteration, but generally produces slightly worse performance than TPIS-E.  We also find that the TPIS-E method outperforms PT-HMC in targets with entropic barriers (thin elongated channels as in the modified quartic, see bottom row of Figure~\ref{fig:Samples2D}), due to the effective targeting of critical transition paths.  We find that the additional flexibility to to use different step sizes for the transport-diffusion processes $\Delta t$ and the reweighting process $\Delta t_2$ in Algorithm~\ref{alg:wittensamplingexpweigh} allows to improve sample quality, particularly in targets with a combination of energetic and entropic barriers (see bottom row Figure~\ref{fig:Samples2D}).  In lower dimensional targets with entropic barriers,  $\Delta t_2 < \Delta t$ produces better results, likely for similar reasons that tempering is effective in Sequential Monte Carlo .  However, in the higher dimensional problems, $\Delta t_2 > \Delta t$ yielded superior results.  We hypothesise that this is due to the need to more aggressively resample in higher dimensions, due to the relative sparsity of transition pathways in $\mathbb{R}^d$.  Automatic selection of step sizes and temperatures is an important line for future work. 
 The TPIS-FK was on occasion found to quickly relax onto a single dominant transition pathway instead of distributing particles evenly between paths (see Figure~\ref{fig:plotgramhist} for a representative example).  This explains similar performance between ULA and TPIS-FK in the 20D Gaussian mixture experiment (see also Appendix~\ref{app:asmcres} for similar results for a 50D Gaussian mixture). A potential strategy to mitigate this is to invoke the importance sampling step only when the effective sample size goes below a certain threshold, as proposed in \cite{Lelievre2024}. 

\subsection{Molecular dynamics: Lennard Jones atomic configuration}
As a more realistic toy problem, we consider sampling atomic configurations from the Lennard-Jones potential \cite{Dellago1998TPS,Wales2003EnergyLandscapes} in $\mathbb{R}^2$ with 7 atoms.  Although this problem is only 14 dimensional, its energy landscape is highly multi-modal with funnel like geometries.  Known local and global minima from the existing literature are summarised in Figures~\ref{fig:LJ_global}-\ref{fig:LJ_local}. As a ground truth sample from $e^{-\beta V}$ is unavailable for this problem, we rely on known local and global minima to assess performance of the methods. The form of the potential and further details of the experimental setup can be found in Appendix~\ref{app:lenjones}. 

\begin{figure}
\begin{center}
    \includegraphics[width=0.9\linewidth]{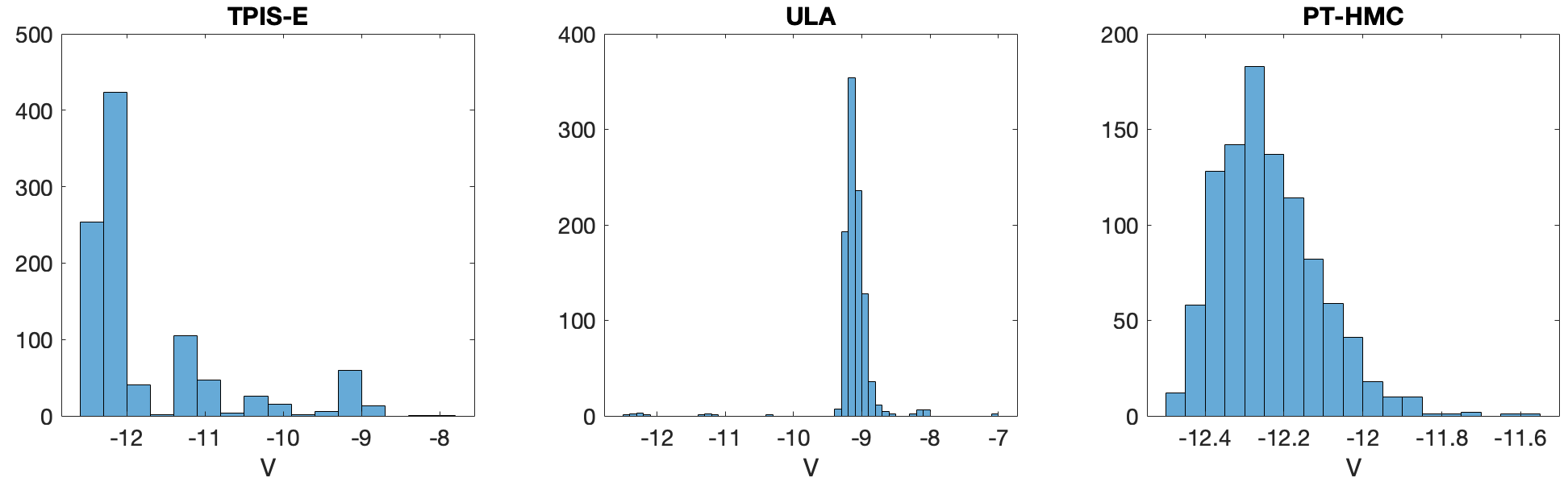}
\caption{Distribution of potential energy of final sample for (from left to right): TPIS-E, ULA, PT-HMC.  The TPIS-E samples global and local minima more effectively than benchmarks.}
\label{fig:LJenergyhist}
\end{center}
\end{figure}

We find that the TPIS-E samples both global and local minima, reflective of $e^{-\beta V}$, more effectively than benchmarks.  We demonstrate this qualitatively in Figure~\ref{fig:LJenergyhist} which shows the distribution of energies of the final samples.  TPIS-E samples known local minima near $\approx -11.5$, as well as other local minima in addition to the global minimum at $-12.535$.  Other methods are heavily biased towards a single mode, and ULA is slow to populate the basin of the global minimum.  In the absence of a quantitative comparison to a ground truth sample, we refer to an analogy of a Gaussian mixture where samples with poor spread collapse to a single mode.  However, the histograms in  Figure~\ref{fig:LJenergyhist} do not provide information about whether the relative proportions in each mode (basin) have been correctly estimated. 
Similar to the synthetic experiments, we find that the TPIS-E method is considerably cheaper than the best benchmark, PT-HMC, where average runtimes were 2.8, 3.3 and 11.2 seconds for ULA, TPIS-E and PT-HMC respectively. Identified atomic structures can be found in Figures~\ref{fig:LJ_global}-\ref{fig:LJ_local} accompanied by discussion in Appendix~\ref{app:lenjones}. 

\section{Conclusion}

We introduced a new algorithm, TPIS, to improve sampling of $\pi \propto e^{- V}$ with $V$ strongly multi-modal.  Inspired by connections between diffusion processes, Witten PDEs on 1-forms and transition path theory, our approach involves targeting transition paths between modes before returning to inexpensive overdamped Langevin dynamics for sampling within approximately convex basins.  It makes use of Hessian information in the potential and exploits theoretical fast relaxation of Witten PDEs to reaction pathways. We present two numerical discretisation schemes, TPIS-E and TPIS-FK and demonstrate that overall, both approaches yield improvements over ULA and a standard annealed SMC while remaining competitive or superior to more expensive parallel tempering.

\begin{ack}
S.P gratefully acknowledges the UNSW Special Studies Program (SSP) for funding that supported this research.  This research was supported partially by the Australian Government through the Australian Research Council's Discovery Projects funding scheme (project DP260101187). 
P.P. gratefully acknowledges financial support from NVIDIA through its Academic Grant Program and from the Engineering and Physical Sciences Research Council (EPSRC) under grant UKRI7922.

\end{ack}

%\section*{References}

\bibliographystyle{plain}
% Picks the right relative path whether PWD is NeurIPS26/ (local) or project root (Overleaf)
\IfFileExists{mybibfile.bib}{\bibliography{mybibfile}}

\appendix

\section{Spectral properties of Witten Operators}

We first collect some important properties of the Fokker-Planck operator $\mathcal{L}^\ast$ and the so-called Witten operator, $H_W^\ast$.  Recall the generator of the backward overdamped Langevin dynamics for any $f(x): \mathbb{R}^d \rightarrow \mathbb{R}$ and $f \in C^2$,
    \begin{align}
        \label{eq:backward}
        \mathcal{L}f(x) =  -\nabla V(x) \cdot \nabla f(x) + \beta^{-1} \Delta f(x). 
    \end{align}
Under Assumption~\ref{ass:confineV}, it is well-known that $\mathcal{L}$ is self-adjoint on the weighted space $L^2(\pi)$ and $H_W^\ast$ is self-adjoint on $L^2(\pi^{-1})$ .  Note that $||f||_L^2(\pi) = \int |f(x)|^2 \pi(x) dx$ for scalar valued or vector valued $f$. Furthermore, under Assumption~\ref{ass:confineV} its spectrum is discrete and its eigenfunctions form an orthonormal basis in $L^2(\pi)$.  We use the notation 
\begin{align*}
    \mathcal{L} \psi_k^R &= -\lambda_k \psi_k^R, \\
    \mathcal{L}^\ast \psi_k^L &= -\lambda_k \psi_k^L, 
\end{align*}
for $k = 0, 1, 2, \dots $, to denote the right and left eigenfunctions respectively.  These eigenfunctions are related pointwise by $\psi_k^L(x) =\pi(x) \psi_k^R(x)$ and $\psi_k^R \in L^2(\pi)$ and $\psi_k^L \in L^2(\pi^{-1})$ \cite{pavliotis2014stochastic}. 
The eigenvalues satisfy $0 = \lambda_0 < \lambda_1 \leq \lambda_2 \leq \dots $ and are real and non-negative. Furthermore, $\psi_0^R(x)$ is a constant function on $\mathbb{R}^d$ and $\psi_0^L = \pi$, the invariant density of \eqref{eq:old}.  Finally, it is known that there is exactly one exponentially small eigenvalue corresponding to each local minima of $V$. Note also that the eigenvalues and eigenfunctions themselves depend on $\beta$.

The so-called spectral gap, or the first non-zero eigenvalue with multiplicity 1 in the case of overdamped Langevin dynamics, is now well-established as controlling the rate of convergence (in $L^2(\pi)$) of reversible diffusions to its invariant density.  Entropy based convergence rates instead typically rely on the so-called Log Sobolev constant.

For a review of the properties of the Witten Laplacian on 1-forms we refer the interested reader to ~\cite{helffer1985puits,le2013precise,helffer2006semi,helffer1985puits2,dimassi1999spectral, Lelievre2024}. The results in these papers suggest that in the small noise regime, the Witten Laplacian has exactly $m_1$ (small) eigenvalues where $m_1$ is the index-1 saddle points of $V$. 

Note that $H_W^\ast$ has two possible types of eigenfunctions. As will be shown in the below lemma, every non-constant eigenfunction of $\mathcal L$ can be paired to a $1$-form eigenmode through its gradient; this set of eigenfunctions is sometimes referred to as the exact sector. However, the $1$-form spectrum can also contain a so-called coexact sector, whose eigenfunctions are paired with eigenfunctions of the $2$-form Witten operator and may represent loop-like transition structures rather than gradients of scalar reaction coordinates. 

The below Lemma characterises the eigenfunctions of $H_W^\ast$, for the special case where the coexact sector is empty (as is considered in Propositions~\ref{prop:wittenrelax} and \ref{prop:wittenrelaxspeed}).  A similar result is presented in a slightly different form in \cite[Section 4.1]{tanase-nicola_metastable_2004}.
\begin{lemma}
    \label{lem:eigpairing}
  Given Assumption~\ref{ass:confineV}, $H_W^\ast$ has a real discrete spectrum.  Assume further that coexact sector is empty.  Then the spectrum is characterised by 
    \begin{align*}
        H_W \xi_k^R = -\lambda_k \xi_k^R; \quad H_W^\ast \xi_k^L  = -\lambda_k \xi_k^L, \enskip k = 1, 2, 3, \dots 
    \end{align*}
    where $\{\lambda_k\}_{k = 1,2, \dots}$ are the eigenvalues of $\mathcal{L}$ and 
    \begin{align*}
        \xi_k^R(x) &= \nabla \psi_k^R (x), \\
        \xi_k^L(x) &= \pi(x)  \nabla \psi_k^R(x).
    \end{align*}
\end{lemma}
\begin{proof}
    Consider the gradient 
    \begin{align}
        \label{eq:gradbackFP}
        \nabla (\mathcal{L}f(x)) &= -\nabla (\nabla V(x) \cdot \nabla f(x) ) + \beta^{-1} \nabla \Delta f(x), \\
        &= -\nabla^2V(x)\nabla f(x) - (\nabla^2 f(x))^\top \nabla V(x)  + \beta^{-1} \nabla \Delta f(x) ,
    \end{align}
    since the Hessian $\nabla^2V$ is symmetric. Now consider the adjoint which for any ${\bf \Phi}, {\bf g}$,
    \begin{align*}
        \langle H_W^\ast {\bf \Phi}, {\bf g} \rangle =  \langle  {\bf \Phi}, H_W {\bf g} \rangle,
    \end{align*}
    where $\langle {\bf \Phi}, {\bf g} \rangle = \int {\bf \Phi}(x)^\top {\bf g}(x) dx $ indicates the Lebesgue $L^2$ inner product throughout this proof.
    Since $H_W^\ast := \mathcal{L}^\ast - \nabla^2 V$ we need only consider the second term and since $\nabla^2V$ is a symmetric matrix, we have $ -\langle \nabla^2 V {\bf \Phi}, {\bf g} \rangle =  -\langle \nabla^2 V {\bf g}, {\bf \Phi} \rangle$
    from which we can immediately obtain  
    \begin{align*}
        H_W = \mathcal{L} - \nabla^2V ,
    \end{align*}
    where $\mathcal{L}$ acts component-wise on vector functions.  Now it holds that 
    \begin{align}
        \nonumber 
        \nabla \mathcal{L} f = -\nabla \left( \nabla V^\top \nabla f \right) + \beta^{-1} \nabla \Delta f  &= -\nabla^2 V \nabla f - \nabla^2 f \nabla V + \beta^{-1}\nabla \Delta f, \\
        \label{eq:HWgradident}
        &= -\nabla^2 V \nabla f + \sum_{i=1}^d \mathcal{L}(\nabla f)_i= H_W \nabla f, 
    \end{align}
     where the notation $[A]_i$ denotes the $i$th row of a matrix $A$.
    Under Assumption~\ref{ass:confineV}, $\mathcal{L}$ has a discrete spectrum in $L^2(\pi)$ with left and right eigenfunctions as described earlier.  Combining this with \eqref{eq:HWgradident} yields 
    \begin{align*}
        H_W \nabla \psi_k^R = \nabla \mathcal{L} \psi_k^R = -\lambda_k \nabla \psi_k^R,
    \end{align*}
    from which we immediately conclude that $\nabla \psi_k^R$ for $k = 1, 2, 3, \dots$ are eigenfunctions of $H_W$ with associated eigenvalues $\lambda_k$.  Note that since $\psi_0^R$ is a constant function with associated eigenvalue $\lambda_0 = 0$, it is lost when taking the gradient. 

    Now for $H_W^\ast$, recall first that for $f \in C^2$, 
    \begin{align*}
        \mathcal{L}^\ast (\pi f) &= \nabla \cdot (\pi f \nabla V) + \beta^{-1} \Delta (\pi f) ,\\
        %& = \pi \nabla \cdot (f \nabla V) + f \nabla \pi \cdot \nabla V + T f \Delta \pi + T \pi \Delta f + 2T\nabla \pi \cdot \nabla f \\
        %& = \pi \nabla \cdot (f \nabla V) + f \nabla \pi \cdot \nabla V - f \nabla \cdot ( \pi \nabla V)  + T \pi \Delta f + 2T\nabla \pi \cdot \nabla f\\
        & = \pi \nabla \cdot (f \nabla V) + f \nabla \pi \cdot \nabla V - f \nabla \pi  \cdot  \nabla V - f \pi \Delta V  + \beta^{-1} \pi \Delta f + 2\beta^{-1}\nabla \pi \cdot \nabla f,\\
        & = \pi \nabla  f \cdot  \nabla V + \pi f \Delta V  - f \pi \Delta V + \beta^{-1} \pi \Delta f - 2\pi \nabla V \cdot \nabla f,\\
        & = -\pi \nabla V \cdot \nabla f + \beta^{-1} \pi \Delta f = \pi \mathcal{L} f,
    \end{align*}
    using $\nabla \pi = -\beta \nabla V \pi $. Now due to \eqref{eq:HWgradident},   
    \begin{align*}
        H_W^\ast(\pi \nabla f) = \mathcal{L}^\ast( \pi \nabla f)  - \pi \nabla^2 V \nabla f  = \pi \mathcal{L} \nabla f - \pi \nabla^2V \nabla f = \pi H_W \nabla f = \pi \nabla \mathcal{L} f ,
    \end{align*}
    where again $\mathcal{L}$ acts elementwise on $\nabla f$.  So then letting $f = \psi_k^R$,
    \begin{align*}
        H_W^\ast (\pi \nabla \psi_k^R) = \pi \nabla \mathcal{L} \psi_k^R = -\pi \lambda_k \nabla \psi_k^R ,
    \end{align*}
    from which we conclude that $\xi_k^L = \pi \nabla \psi_k^R$. 
\end{proof}

\section{Proofs}

\subsection{Proof of Proposition~\eqref{prop:wittenrelax}}
\label{app:proofwittenrelax}

We first outline an important assumption as stated in \cite{Bovier2004} for the proof of Proposition~\ref{prop:wittenrelax}.
\begin{assumption}
\label{ass:minsadV} The following conditions on the potential $V$ hold:
     \begin{enumerate}
        \item Every critical point of $V(x)$ is non-degenerate, i.e. $\det \nabla^2 V(x) \neq 0$ for all $x \in \mathbb{R}^d$;
        \item $V$ has two local-minima  $\{x_i^\ast\}$ for $i = 1,2$ and a single index-1 saddle point $\{z^\ast\}$.  Recall $z^\ast$ is index-1 saddle if $\nabla V(z^\ast) = 0$ and $\nabla^2 V(z^\ast)$ has exactly one negative eigenvalue.  Furthermore there are no index-k saddle points for $k \geq 2$; 
        \item $V$ is such that $\lambda_1 < \lambda_2$ (i.e. $\lambda_1 \neq \lambda_2$) and the spectral gap occurs between $\lambda_2$ and $\lambda_1$.
    \end{enumerate}
\end{assumption}

We first briefly recall some facts from the Transition Path Theory literature, see for instance \cite[section 6]{Vanden-Eijnden2006}, restricted to potentials with 2 local minima or metastable states which we refer to as $A$ and $B$.  An essential object here will be the so-called committor function. More specifically, let $q_+(x)$ denote the forward committor which is the probability that a trajectory $x_t$ of \eqref{eq:old} reaches $B$ before $A$ given $x_0 = x$ with $x \in (A \cup B)^c$. Similarly, $q_- (x)$ denotes the backward committor function which is the probability that a trajectory $x_t$ of \eqref{eq:old}  came from $A$ rather than $B$ given $x_0 = x$.  In the case of reversible diffusions, such as the overdamped Langevin, it holds that $q_+(x) = 1 - q_-(x)$, so that we may work entirely in terms of either the forward or backward committor. We work with the former and drop the subscript $+$ from now onwards. As described in \cite[Section 3]{Vanden-Eijnden2006}, for particles evolving according to \eqref{eq:old},  $q$ solves a (steady state) backward equation with Dirichlet boundary conditions, 
\begin{align}
    \label{eq:backcommit}
    %\mathcal{L} q(x) &= -\nabla V(x)^\top  \nabla q(x) + T\, \text{Tr}[\nabla^2 q(x)] = 0 \\
    \mathcal{L} q(x) &= -\nabla V(x)^\top  \nabla q(x) + \beta^{-1} \, \Delta q(x) = 0, \quad x \in \mathbb{R}^d \setminus (A \cup B)  \\
    &\text{subject to} \quad q(x)|_{x \in \partial A} = 0, \enskip q(x)|_{x \in \partial B} = 1.
\end{align}
Now consider $J_{AB}(x)$, the  reaction current betwen $A$ and $B$.  This vector field describes the average flow of so-called reactive trajectories between $A$ and $B$, given the trajectory starts in $(A \cup B)^c$.    The streamlines of $J_{AB}$ can be used to define regions in space that contribute heavily (in that particles pass through this region on their way from $A$ to $B$) or negligibly.  As shown in \cite[Section 6]{Vanden-Eijnden2006}, this current field can be written in terms of the committor function as 
\begin{align}
\label{eq:JAB_reversible}
    J_{AB}(x) = \beta^{-1} \,  \pi(x) \nabla q(x).  
\end{align}
The spectral characteristics of the committor (also known as equilibrium potentials as in \cite{bovier_metastability_2005} ) as well as mean exit times from metastable states has been studied extensively in the dynamical systems literature.  In particular, the (normalised) eigenfunctions of $\mathcal{L}$ can be written in terms of the committor function, as shown in \cite[Theorem 1.3]{bovier_metastability_2005}. We will use this result from a slightly different perspective to show that the committor can be well approximated by the dominant eigenfunction of $\mathcal{L}$.
Applying \cite[Theorem 1.3]{bovier_metastability_2005} and re-arranging, we obtain that there exists a $\delta > 0$ such that 
\begin{align}
    \label{eq:commitcont}
    \norm{\frac{q(x)}{||q||_{L^2(\pi)}} - \phi_1(x)}_{L^2(\pi)} \leq C_1 e^{-\delta \beta },
\end{align}
where $\phi_1(x) = \frac{\psi_1^R(x)}{||\psi_1^R||_{L^2(\pi)}}$,
for some $C_1  > 0$.  In order to characterise the gradient of the committor, we rely on a variational principle for the boundary value problem \eqref{eq:backcommit} and some classical results from Potential Theory (see e.g. \cite[Section 2]{Bovier2004} for a summary).  Recall that problem of solving $\mathcal{L}q = 0$ subject to Dirichlet boundary conditions  can be equivalently represented as a minimisation probem in $L^2(\pi)$,
\begin{align*}
	\inf_{q \in \mathcal{Q}_{A,B}} \mathcal{E}(q,q),
\end{align*}
where $\mathcal{Q}_{A,B}$ is the set of admissible functions satisfying the boundary conditions in \eqref{eq:backcommit} and  $\mathcal{E}$ is the Dirichlet energy $\mathcal{E}(f,g) := -\langle f, \mathcal{L}g \rangle_{L^2(\pi)} = \beta^{-1}  \int \nabla f(x)^\top \nabla g(x) \pi(x) dx$.  The Dirichlet energy of $q$ satisfying \eqref{eq:backcommit}  (restricting to the case $\lambda = 0$ there to match \eqref{eq:backcommit}) is equal to the so-called `capacity',
\begin{align*}
	\text{cap}_{A}(B) := \int_{\partial A} e^{-\beta V(x)} \sigma_{A,B} (dx) ,
\end{align*}
where $\sigma_{A,B}$ is the equilibrium measure on $\partial A$ characterising the boundary flux measure, see (2.15) in \cite{Bovier2004}.  From this, we obtain that
\begin{align*}
	\text{cap}_{A}(B) = \beta^{-1} \int_{(A \cup B)^c} |\nabla q|^2 \pi (x) dx,
\end{align*}
where $q$ solves \eqref{eq:backcommit}.  Since $\nabla q = 0$ in the interior of $A, B$, we have that $ \int_{(A \cup B)^c} |\nabla q|^2 \pi (x) dx = \int_{\mathbb{R}^d} |\nabla q(x)|^2 \pi(x)dx =: ||\nabla q||_{L^2(\pi)}^2$ and so
\begin{align*}
    \mathcal{E}(\bar{q}, \bar{q}) = \frac{\text{cap}_A(B)}{||q||^2_{L^2(\pi)}}.
\end{align*}
The remaining crucial element is Theorem 1.2 in \cite{bovier_metastability_2005} where a control on the capacity is established in terms of the eigenvalues of $\mathcal{L}$, i.e. 
\begin{align*}
	\lambda_1 = \frac{\text{cap}_A(B)}{||q||^2_{L^2(\pi)}}(1 + r_\beta),
\end{align*}
where $|r_\beta| \leq C_2 e^{-\delta \beta }$.  Rearranging and using a taylor expansion $\frac{1}{1 + r_\beta} = 1 - r_\beta + O(r_\beta^2)$, we have that 
\begin{align*}
	\text{cap}_A(B) = \lambda_1 ||q||_{L^2(\pi)}^2 (1 - r_\beta + O(r_\beta^2)),
\end{align*}
Combining all and letting $\bar{q} := \frac{q(x)}{||q||_{L^2(\pi)}}$ yields 
\begin{align*}
    \mathcal{E} \left(\bar{q}, \bar{q}  \right) \leq  \lambda_1 (1 + \eta_\beta), 
\end{align*}
where $|\eta_\beta| \leq C_3 e^{-\delta \beta}$. Then 
\begin{align}
    \beta^{-1} \norm{\nabla \bar{q} - \nabla \phi_1}_{L^2(\pi)}^2 &= \mathcal{E}(\bar{q} - \phi_1, \bar{q} - \phi_1) = \mathcal{E}(\bar{q}, \bar{q}) + \mathcal{E}(\phi_1, \phi_1) - 2 \mathcal{E}(\bar{q}, \phi_1), \\
    \label{eq:gradqdiff}
    & \leq \lambda_1(1 + \eta_\beta) + \lambda_1 - 2\lambda_1 \langle \bar{q}, \phi_1 \rangle_{L^2(\pi)}.
\end{align}
using the definition of the Dirichlet form, $\mathcal{E}(\phi_1, \phi_1) = -\langle \phi_1, \mathcal{L} \phi_1 \rangle_{L^2(\pi)} = -\langle \phi_1, -\lambda_1 \phi_1 \rangle_{L^2(\pi)} =\lambda_1$.  Furthermore, since $||\bar{q}||_{L^2(\pi)} = ||\phi_1||_{L^2(\pi)} = 1$, we have $\norm{\bar{q} - \phi_1}^2_{L^2(\pi)} = 2 -2\langle \bar{q}, \phi_1 \rangle_{L^2(\pi)}$.  Substituting into \eqref{eq:gradqdiff} and using \eqref{eq:commitcont} yields 
\begin{align}
\label{eq:qgraddiffineq}
\beta^{-1} \norm{\nabla \bar{q} - \nabla \phi_1}_{L^2(\pi)}^2 \leq \lambda_1 \eta_\beta + \lambda_1 \norm{\bar{q} - \phi_1}_{L^2(\pi)} \leq \lambda_1 C_4 e^{-\delta \beta}.
 %   \beta^{-1} \norm{\nabla \bar{q} - \nabla \phi_1}_{L^2(\pi)}^2 \leq \lambda_1 r_T + \lambda_1 \norm{\bar{q} - \phi_1}_{L^2(\pi)} \leq \lambda_1 r_T + \lambda_1 C_1 e^{-\delta/T}
\end{align}
Finally, recall from Lemma~\ref{lem:eigpairing} that $\xi_1^L = \pi \nabla\psi_1^R = \pi ||\psi_1^R||_{L^2(\pi)} \nabla \phi_1 $ with $\xi_1^L \in L^2(\pi^{-1})$.  Then returning to the expression for the committor in \eqref{eq:JAB_reversible}, we have that 
\begin{align*}
    \frac{J_{AB}}{||J_{AB}||_{L^2(\pi^{-1})}} -  \frac{\xi_1^L}{||\xi_1^L||_{L^2(\pi^{-1})}} =  \pi \left(\frac{\nabla q}{||\nabla q||_{L^2(\pi)}} -   \frac{\nabla \phi_1}{||\nabla \phi_1||_{L^2(\pi)}} \right),
\end{align*}
since $||J_{AB}||_{L^2(\pi^{-1})} = \beta^{-1} \int \pi(x) |\nabla q(x)|^2 dx = \beta^{-1} ||\nabla q||_{L^2(\pi)}$. Similarly,
\begin{align*}
    \norm{\frac{J_{AB}}{||J_{AB}||_{L^2(\pi^{-1})}} - \frac{\xi_1^L}{||\xi_1^L||_{L^2(\pi^{-1})}}}_{L^2(\pi^{-1})} &= \norm{\frac{\nabla q}{||\nabla q||_{L^2(\pi)}} -    \frac{\nabla \phi_1}{||\nabla \phi_1||_{L^2(\pi)}}}_{L^2(\pi)} \\
    & \leq \beta \lambda_1 C_4 e^{-\delta \beta},
\end{align*}
using \eqref{eq:qgraddiffineq} and the fact that the same inequality holds for the difference of the normalised gradients and noting that $\beta e^{-c\beta} \rightarrow 0$ as $\beta \rightarrow \infty$. 

\subsection{Proof of Proposition~\eqref{prop:wittenrelaxspeed}}
\label{app:proofwittenrelaxspeed}

In the below, we characterise the normalised form of ${\bf \Phi}_t(x)$, as the goal is to characterise time to relax onto the shape of the dominant eigenfunction.  Here we work in $L^2(\pi^{-1})$ where it is known that $H_W^\ast$ is self-adjoint.  Using the Dirichlet energy as defined in Appendix~\ref{app:proofwittenrelax}, it holds that $||\xi_k^L||_{L^2(\pi^{-1})}^2 = \beta \lambda_k$ and we work with the normalised eigenfunctions $\bar{\xi}_k^L := \frac{\xi_k^L}{||\xi_k^L||_{L^2(\pi^{-1})} }$ which forms an orthonormal basis (of the gradient type subspace) in $L^2(\pi^{-1})$.  Under the assumption on ${\bf \Phi}_0$, the solution of \eqref{eq:wittennonhermit}  can be expressed in terms of a spectral expansion involving only the eigenfunctions that are of gradient type\footnote{when this assumption is not satisfied, there may be additional eigenfunctions corresponding to loop structures, as discussed in \cite{tanase-nicola_metastable_2004}}, as characterised in Lemma~\ref{lem:eigpairing}.  That is, 
\begin{align*}
    {\bf \Phi}_t(x) = \sum_{k=1}^\infty a_k e^{-\lambda_k t} \bar{\xi}_k^L(x),
\end{align*}
where $a_k:= \langle {\bf \Phi_0}, \bar{\xi}_k^L \rangle_{L^2(\pi^{-1})}$ and $\{\lambda_k\}$ are the same eigenvalues of $\mathcal{L}$ for $k \geq 1$.  Since $\lambda_1 > 0$, we have that ${\bf \Phi}_t(x) \rightarrow {\bf 0}$ as $t \rightarrow \infty$.  Also its norm is given by 
\begin{align*}
    ||{\bf \Phi}_t ||_{L^2(\pi^{-1})} &= \left(\sum_{k=1}^\infty |a_k|^2 e^{-2\lambda_k t } \right)^{1/2}  = e^{-\lambda_1 t} \left(\sum_{k=1}^\infty |a_k|^2 e^{-2(\lambda_k-\lambda_1) t } \right)^{1/2} =: e^{-\lambda_1 t} s_t, 
\end{align*}
so that 
\begin{align*}
    \frac{ {\bf \Phi}_t(x)}{||{\bf \Phi}_t ||_{L^2(\pi^{-1})}} = %\frac{a_1 \bar{\xi}_1^L(x) + \sum_{k=2}^\infty a_k e^{-(\lambda_k - \lambda_1) t} \bar{\xi}_k^L(x)}{ \left(\sum_{k=1}^\infty |a_k|^2 e^{-2(\lambda_k-\lambda_1) t }  \right)^{1/2}},
    \frac{a_1 \bar{\xi}_1^L(x) + \sum_{k=2}^\infty a_k e^{-(\lambda_k - \lambda_1) t} \bar{\xi}_k^L(x)}{ s_t},
\end{align*}
and rearranging yields 
\begin{align*}
    \norm{\frac{ {\bf \Phi}_t(x)}{||{\bf \Phi}_t ||_{L^2(\pi^{-1})}} - \frac{a_1 \bar{\xi}_1^L(x) }{s_t}}_{L^2(\pi^{-1})} &= \norm{\frac{\sum_{k=2}^\infty a_k e^{-(\lambda_k - \lambda_1) t} \bar{\xi}_k^L(x)}{ s_t}}_{L^2(\pi^{-1})}, \\
    & = \frac{1}{s_t} \left( \sum_{j,k = 2}^\infty a_j a_k e^{-(\lambda_j + \lambda_k - 2\lambda_1)t} \langle \bar{\xi}_j^L, \bar{\xi}_k^L \rangle_{L^2(\pi^{-1})} \right)^{1/2},\\
    & = \frac{1}{s_t} \left( \sum_{k = 2}^\infty |a_k|^2 e^{-2(\lambda_k - \lambda_1)t}  \right)^{1/2},\\
   % & \leq \frac{e^{-(\lambda_2 - \lambda_1)t}}{s_t} \left( \sum_{k=2}^\infty |a_k|^2  \right)^{1/2} \\
   % &\leq \frac{\sum_{k=2}^\infty |a_k| e^{-(\lambda_k - \lambda_1) t} \norm{\bar{\xi}_k^L}_{L^2(\pi^{-1})}}{ \left(\sum_{k=1}^\infty |a_k|^2 e^{-2(\lambda_k-\lambda_1) t }  \right)^{1/2}} \\
    & \leq \frac{e^{-(\lambda_2 - \lambda_1) t}}{|a_1|} \left(\sum_{k=2}^\infty  |a_k|^2 \right)^{1/2},
  %  & \leq e^{-(\lambda_2 - \lambda_1) t} \sum_{k=2}^\infty \frac{ |a_k|  }{  |a_1|}
\end{align*}
using that $\{\bar{\xi}_k^L\}$ is an orthonormal basis and that $s_t^2 = \sum_{k=1}^\infty |a_k|^2 e^{-2(\lambda_k-\lambda_1) t }  \geq |a_1|$.  Finally, $\sum_{k=2}^\infty  |a_k|^2 < \infty$ since ${\bf \Phi}_0 \in L^2(\pi^{-1})$.  That is, the solution of \eqref{eq:wittennonhermit} relaxes onto the shape of $\xi_1^L(x)$ exponentially at rate $\lambda_2 - \lambda_1$. 

Compare this property with the Fokker-Planck operator $\mathcal{L}^\ast$.  We have 
\begin{align*}
    \rho_t(x) = \sum_{k=0}^\infty c_k e^{-\lambda_k t} \psi_k^L(x) ,
\end{align*}
recalling that $\psi_k^L \in L^2(\pi^{-1})$ denotes the $k$th eigenfunction of $\mathcal{L}^\ast$ and $c_k = \langle \rho_0, \psi_k^L \rangle_{L^2(\pi^{-1})}$ .  By the same line of reasoning, we have that 
\begin{align*}
      \norm{\frac{ \rho_t(x)}{||\rho_t ||_{L^2(\pi^{-1})}} - \frac{c_1 \psi_0(x) }{ \left(\sum_{k=0}^\infty |c_k|^2 e^{-2(\lambda_k-\lambda_0) t }  \right)^{1/2}}}_{L^2(\pi^{-1})} %&= \norm{\frac{\sum_{k=1}^\infty c_k e^{-(\lambda_k - \lambda_0) t} \psi_k(x)}{ \left(\sum_{k=0}^\infty |c_k|^2 e^{-2(\lambda_k-\lambda_0) t }  \right)^{1/2}}}_{L^2(\pi)} \\
    %&\leq \frac{\sum_{k=1}^\infty |c_k| e^{-(\lambda_k - \lambda_0) t} \norm{\psi_k}_{L^2(\pi)}}{ \left(\sum_{k=0}^\infty |c_k|^2 e^{-2(\lambda_k-\lambda_0) t }  \right)^{1/2}} \\
  %  & \leq e^{-(\lambda_1 - \lambda_0) t} \sum_{k=1}^\infty  \frac{|c_k|  }{  |c_0|},
  \leq \frac{e^{-(\lambda_1 - \lambda_0) t}}{|c_0|} \left(\sum_{k=1}^\infty  |c_k|^2 \right)^{1/2},
\end{align*}
yielding the well-known result that Fokker-Planck dynamics (Langevin or Wasserstein Gradient Flow dynamics in this context) relaxes onto a density proportional to $\psi_0^L(x) = \pi(x)$ at rate $\lambda_1$, since $\lambda_0 = 0$.

\subsection{Derivation of \eqref{eq:unnormjointkappa}}
\label{app:derivjoint}

In the below we detail calculations missing from Section 6 of \cite{tanase-nicola_metastable_2004}.  The particle position and unit-normalised tangential direction dynamics are
\begin{align}
    dX_t &= -\nabla V(X_t)dt + \sqrt{2\beta^{-1}}dW_t,  \\
    \label{eq:uode}
    dU_t &= -(I - U_t U_t^\top) \nabla^2 V(X_t) U_t dt ,
\end{align}
where $X_t \in \mathbb{R}^d$ and $U_t \in S^{d-1}$ where $S^{d-1}$ denotes the unit sphere in $\mathbb{R}^d$.  The associated Fokker-Planck equation for the joint density $p_t(x,u): \mathbb{R}^d \times S^{d-1} \rightarrow \mathbb{R}^d$ is straightforwardly obtained as 
\begin{align}
    \label{eq:jointdensxu}
    \partial_t p_t(x,u) = \nabla_x \cdot (p_t(x,u) \nabla V(x)) + \beta^{-1} \Delta_x p_t(x,u) + \nabla_u \cdot ((I - uu^\top)\nabla^2V(x)\, u \, p_t(x,u) ). 
\end{align}
Its marginal average $\tilde{{\bf \Phi}}_t(x) := \int_{S^{d-1}} u p_t(x,u) du$ is obtained using integration by parts formula on the sphere, $\int_{S^{d-1}} \phi \nabla_{S^{d-1}} \cdot \psi d\omega = -\int_{S^{d-1}} \psi \cdot \nabla_{S^{d-1}}  \phi d\omega $ where $d\omega$ indicates the surface measure (which we denote by $du$ with a slight abuse of notation).  That is, 
\begin{align*}
   &\partial_t \tilde{{\bf \Phi}}_t(x) = \int_{S^{d-1}}  u\partial_t p_t(x,u) du, \\
 %  &= \int u \nabla_x \cdot (p_t(x,u) \nabla V(x)) + \beta^{-1} u\Delta_x p_t(x,u) + u \nabla_u \cdot ((I - uu^\top)\nabla^2V(x)\, u \, p_t(x,u) ) du \\
   & =  \nabla_x \cdot \left(\nabla V(x) \int_{S^{d-1}} up_t(x,u) du\right) + \beta^{-1} \Delta_x \int_{S^{d-1}} up_t(x,u) du, \\
   & + \int_{S^{d-1}} u \nabla_u \cdot ((I - uu^\top)\nabla^2V(x)\, u \, p_t(x,u) ) du, \\
   & = \mathcal{L}^\ast \tilde{{\bf \Phi}}_t(x) -\int_{S^{d-1}} (I - uu^\top)\nabla^2V(x)\, u \, p_t(x,u)  du, \\
   & = \mathcal{L}^\ast \tilde{{\bf \Phi}}_t(x) - \nabla^2 V(x) \tilde{{\bf \Phi}}_t(x) + \int_{S^{d-1}} u u^\top \nabla^2 V(x) u p_t(u,x) du ,
\end{align*}
with interchange of differentiation and integration under Assumption~\ref{ass:confineV} and where $\mathcal{L}^\ast$ acts elementwise on $\tilde{{\bf \Phi}}_t$.  Notice that there is an extra term $\int_{S^{d-1}} u f(u,x)  p_t(u,x) du $ where $f(u,x):= u^\top \nabla^2 V(x) u$ compared to the Witten PDE on 1-forms \eqref{eq:wittennonhermit}.  Direct inspection shows that this term can be removed by subtracting $f(u,x) p_t(u,x)$ from \eqref{eq:jointdensxu}, yielding \eqref{eq:unnormjointkappa}.  Furthermore, since \eqref{eq:unnormjointkappa} ensures $||u_t|| = 1$ for all $t \geq 0$, we can equivalently write $f(u,x):= \frac{u^\top \nabla^2 V(x) u}{u^\top u}$.  

\paragraph{Normalised densities} The joint density evolution in  \eqref{eq:unnormjointkappa} corresponds to an unnormalised probability density $\kappa_t(x,u)$.  Let $\bar{\kappa}_t(x,u)$  be the normalised density which evolves according to 
\begin{align*}
    % \partial_t \bar{\kappa}_t(x,u) &= \frac{\partial_t \kappa_t (x,u)}{\int_{S^{d-1}}\int \kappa_t(x,u) dx du} - \frac{\kappa_t(x,u)}{(\int_{S^{d-1}}\int \kappa_t(x,u) dx du)^2 } \int_{S^{d-1}}\int \partial_t \kappa_t (x,u) dx du \\
    % & = \frac{\kappa_t(x,u)f(x,u)}{\int \rho_t(y) dy} - \frac{\rho_t(x)}{(\int \rho_t(y) dy)^2 } \int f(y)\rho_t(y) dy \\
    % & = \mu_t(x) f(x) - \mu_t(x) \int f(y) \mu_t(y) dy 
     \partial_t \bar{\kappa}_t(x,v) &= -\mathcal{L}^\ast\bar{\kappa}_t(x,v) + \nabla_u \cdot ((\nabla^2 V(x) - u^\top\nabla^2 V(x)u)u \bar{\kappa}_t(x,u) ), \\
        & - \left(f(x,u)  - \mathbb{E}_{\bar{\kappa}_t}\left[ f \right] \right)\bar{\kappa}_t(x,u).
\end{align*}

The term $(f(u,x) -\mathbb{E}_{\bar{\kappa}_t})\bar{\kappa}_t$ describes so-called replicator equation which describes the evolution of a population under birth-death dynamics and forms the basis of recent Fisher-Rao gradient flow sampling methods \cite{chen2023sampling, maurais2024sampling, Wang2024, lu2023birth}.  

In this case, the partial average ${\bf \bar{\Phi}}_t(x) := \int_{S^{d-1}} u \bar{\kappa}_t(x,u) du$ evolves according to (by similar reasoning as above)
\begin{align*}
     \partial_t {\bf \bar{\Phi}}_t(x) = H_W {\bf \bar{\Phi}}_t(x) + \mathbb{E}_{\bar{\kappa}_t}[f] {\bf \bar{\Phi}}_t(x).
\end{align*}
In this case, ${\bf \bar{\Phi}}_t(x) = \frac{{\bf \Phi}_t}{Z_t}$ where $Z_t$ denotes a time-dependent scalar constant, which ultimately does not modify the shape of ${\bf \Phi}_t$. 

\subsection{Derivation of \eqref{eq:margwitt}}
\label{app:derivmarginal}

Before deriving \eqref{eq:margwitt}, we first demonstrate that the $x$-marginal of \eqref{eq:jointdenspde} satisfies \eqref{eq:fokkerplanck}.  Let us denote $\rho_t(x) := \int \tilde{\kappa}_t(x,y) dy$ with a slight abuse of notation.  Then    
\begin{align*}
    \partial_t \rho_t(x) = \int \partial_t \tilde{\kappa}_t(x,y) dy &= \nabla_x \cdot \left( \nabla V(x)\int \tilde{\kappa}_t(x,y) dy \right) + \beta^{-1}\Delta_x \int \tilde{\kappa}_t(x,y) dy \\
    & + \nabla^2 V(x) \int \nabla_y \cdot (\tilde{\kappa}_t(x,y) y ) dy, \\
    &= \mathcal{L}^\ast \rho_t + \nabla^2 V(x) \int \nabla_y \cdot (\tilde{\kappa}_t(x,y) y ) dy ,
\end{align*}
once again where interchange of time derivatives and integrals is permitted under Assumption~\ref{ass:confineV}.  Then by expanding via product rule, 
\begin{align*}
    \int \nabla_y \cdot (\tilde{\kappa}_t(x,y) y ) dy  = \int y \cdot \nabla_y \tilde{\kappa}_t(x,y) dy + d\int \tilde{\kappa}_t(x,y) dy. 
\end{align*}
Now assume $\kappa_t(x,y)$ has sufficiently fast tail decay in $\mathbb{R}^d$ for every $x \in \mathbb{R}^d$; this is to be expected under Assumption~\ref{ass:confineV} and so long as $\kappa_0(x,y)$ satisfies the same.  Then by integration by parts with zero boundary term,
\begin{align*}
    \int y \nabla_y \cdot \tilde{\kappa}_t(x,y) dy = -d  \int \tilde{\kappa}_t(x,y) dy ,
\end{align*}
from which we immediately conclude that $\int \tilde{\kappa}_t(x,y) dy$ satisfies \eqref{eq:fokkerplanck}.  By similar reasoning, for $\mu_t := \int_{S^{d-1}} \kappa_t(x,u) du $ and using \eqref{eq:unnormjointkappa},
\begin{align*}
    \partial_t \mu_t = \mathcal{L}^\ast \mu_t + \int_{S^{d-1}} \nabla_u \cdot F(x,u) du  - \int_{S^{d-1}}f(u,x)\kappa_t(x,u)  du  ,
\end{align*}
where $F(x,u) = (I - uu^\top) \nabla^2V(x)u \kappa_t(x,u)$,   Again using product rule and integration by parts on the unit sphere, we trivially obtain $\int_{S^{d-1}} \nabla_u \cdot F(x,u) du =0$.

\subsection{Unit normalisation}
\label{app:unitnorm}

In the dynamics, 
\begin{align*}
     %-\nabla_u \cdot ( uu^\top\nabla^2V(x)u \kappa_t(x,u) ) 
     %dU_t = -(I - U_t U_t^\top) \nabla^2 V(X_t) U_t dt 
     dU_t = - \nabla^2 V(X_t) U_t +U_t U_t^\top \nabla^2 V(X_t) U_t dt ,
\end{align*}
the second term acts purely to normalise, i.e. to guarantee $||U_t|| = 1$.  To see why, consider the non unit normalised form,
\begin{align*}
    dY_t = -\nabla V(X_t)Y_t dt ,
\end{align*}
and since $Y_t^\top Y_t = ||Y_t||^2$,
\begin{align*}
    d(Y_t^\top Y_t) = 2dY_t^\top Y_t = -2 Y_t^\top \nabla^2 V(X_t) Y_t dt ,
\end{align*}
that is, the size of $Y_t$ evolves according to a Hessian weighted norm of $Y_t$, $||Y_t||_{\nabla^2 V(X_t)}$.  Conversely, 
\begin{align*}
    d(U_t^\top U_t) = 2 dU_t^\top U_t = -2U_t^\top \nabla^2 V(X_t)(I - U_t U_t^\top)U_t   dt,
\end{align*}
assuming symmetry of the Hessian which holds under Assumption~\ref{ass:confineV}. Notice that
\begin{align*}
    U_t^\top \nabla^2 V(X_t)(I - U_t U_t^\top)U_t   = U_t^\top \nabla^2 V(X_t) U_t (I - U_t^\top U_t),
\end{align*}
is equal to zero for all $t \geq 0$ iff $(I - U_t^\top U_t) = 0$ for all $t \geq 0$, i.e. when $||U_t|| = 1$.

\section{Experimental details}
\label{app:expdeets}

\subsection{Description of synthetic targets}
\label{app:desctargets}

\paragraph{2D Gaussian mixture}
We consider a 4 component Gaussian mixture for $x \in \mathbb{R}^2$,
\begin{align}
    \label{eq:gaussmix}
    \pi(x) = \sum_{i=1}^c w_i \mathcal{N}(x; \mathbf{m}_i, \Sigma_i),
\end{align}
with $c=4$ and 
\begin{align*}
    w &= \left[\frac{1}{3}, \frac{1}{6}, \frac{1}{3}, \frac{1}{6} \right]^\top; \qquad\qquad
    \mathbf{m}_1 = [3, 3]^\top; \quad\mathbf{m}_2 = [9, 10]^\top; \quad\mathbf{m}_3 = [2, 2]^\top;  \quad\mathbf{m}_4 = [10, 4]^\top \\
    \Sigma_1 &= 0.7 \cdot  \left[ \begin{matrix}
        1 & -0.8377 \\
        -0.8377 & 1
    \end{matrix}  \right]; \quad\Sigma_2 = 0.7 \cdot  \left[ \begin{matrix}
        1 & 0.8377 \\
        0.8377 & 1
    \end{matrix}  \right]; \quad
    \Sigma_4 =  2 \cdot  \left[ \begin{matrix}
        1 & -0.6701 \\
        -0.6701 & 1
    \end{matrix}  \right]. \\
        \Sigma_3 &= \Sigma_1; \quad
\end{align*}
Covariance matrices were randomly generated and then modified to induce complex geometry such as high energy barriers and narrow channels. 

\paragraph{2D modified quartic} Recall a typical double well potential $V(x) = a (x_1^2 - \gamma^2)^2 + b x_2^2$ for  $x \in \mathbb{R}^2$, with $x = [x_1, x_2]$.  Here we consider a modification of the form involving the addition of a Gaussian mixture and Gaussian terms, 
\begin{align*}
    V(x) = a (x_1^2 - \gamma^2)^2 + b x_2^2 +\sum_{i=1}^{g_n} \left(\varepsilon   - c_i e^{-\frac{x_1^2}{2 \sigma^2}} \right) e^{-\frac{(y - {\bf m}_i)^2}{2 \tau^2}} + \delta e^{-\frac{x_1^2}{2 \sigma^2}}  ,
\end{align*}
with $a = \frac{6}{\gamma^4}, b = 1 , \gamma = 2, \delta = 18, \varepsilon = 8,  g_n = 4$, $ {\bf m} =[-1.2, -0.4, 0.4, 1.2]^\top , \tau^2 = 0.01 , \sigma^2 = (0.42 \gamma)^2 $.  The coefficients $c_i$ are given by   
\begin{align*}
    c_i &= p_d + b \, {\bf m}_i^2, \\
    p_d &= a \gamma^4 + \delta + h ,
\end{align*}
where $h = 7.99$.  The parameter $g_n$ controls the number of thin narrow channels in the potential and ${\bf m}$ contains the $x_2$-coordinate of those channels. The parameter $\pm \gamma$ determines the $x_1$-coordinate of quartic wells either side of the narrow channels. This energy landscape consists of both high energy and entropic barriers (the narrow channels at relatively low energy). 

\paragraph{20D Gaussian mixture}
We consider a 3-component Gaussian mixture \eqref{eq:gaussmix} for $x \in \mathbb{R}^{20}$.  This was constructed based on the 3-component Gaussian mixture in 2D used for Figure~\ref{fig:plotgramhist}, with 
\begin{align*}
    w &= \left[0.45, 0.45, 0.1 \right]^\top; \qquad\qquad
    \mathbf{m}_1 = [-4, 0]^\top; \quad\mathbf{m}_2 = [4, 0]^\top; \quad\mathbf{m}_3 = [0, 3]^\top \\
    \Sigma_1 &=  \left[ \begin{matrix}
        0.6 & 0 \\
        0 & 0.4
    \end{matrix}  \right]; \quad\Sigma_3 =   \left[ \begin{matrix}
        2 & 0 \\
        0 & 0.5
    \end{matrix}  \right]; \quad
    \Sigma_2 = \Sigma_1. 
\end{align*}

We then lift this 2D mixture to 20D by keeping the original 2D means and covariances in the first two coordinates, then adding 18 extra dimensions in such a way that separation of components is maintained across most dimensions.  This is done by specifying the mean in each dimension with alternating sign.  Covariance matrices are specified again by keeping the same blocks for the first 2 dimensions.  The covariance matrices for each component are then randomly perturbed for the remaining dimensions by adding a randomly generated positive semi-definite matrix and then symmetrising.

\subsection{Implementation} 
\label{app:implement}

Code to run all experiments can be found at \url{https://github.com/sahanip/TPIS}.  %the Supplementary Material. 
Experiments were all run on a Mac Laptop with 8GB memory, M3 chip.

\paragraph{Initialisation} All experiments for the proposed methods and benchmarks were run with 30 random initial samples.  The intial density was chosen such that its support had minimal overlap with the support of the target, to reflect more realistic cases where high probability regions of the target are not known in advance. All methods were initialised with the same sample for the sake of comparison.

\paragraph{Hyperparameter specification}  Both the proposed methods and ULA require specifying a step size $\Delta t$ and temperature $\beta$.  For the proposed methods, selecting $\beta$ appropriately for the transition path sampling phase is crucial for efficiency. We recommend setting $\beta > 1$ in most applications during this phase as higher temperatures aid in exploration.  For the second phase involving pure Langevin sampling, $\beta$ is set to 1 as is required in sampling from $e^{-V}$.  Both the step sizes and temperature were tuned manually for all methods except PT-HMC. In order to clearly isolate the effects of transition path sampling phase, we adopted the same set of $\beta$ values when implementing ULA. Finally, for the proposed methods, the length of the path sampling phase was determined by the histogram approach for a single initialisation.  The same length was adopted for the remaining runs. All experiments were evaluated with $N = 1000$ particles. A summary of hyperparameters adopted can be found in Table~\ref{tab:hyper}.  

We used MATLAB'S inbuilt hmcSampler package to run PT-HMC.  Tuning of hyperparameters for PT-HMC (step size and number of leapfrog steps per HMC trajectory) was carried out using an automatic tuning function in MATLAB that achieves an acceptance ratio between 0.6 and 0.9.  The temperature ladder was manually selected to balance sample quality and efficiency, valus can be found in Table~\ref{tab:hyper}.  Experiments were repeated across a range of $T_n$ values, where $T_n$ indicates the number of iterations in the outer loop (where swaps between replicas occur) and influences mixing behaviour. The values in Figure~\ref{fig:SliceW1} were obtained by fitting line of best fit to 30 random initialisations each over values $T_n$ where $T_n = N + B + A_n$ with  $A_n \in \{ 100, 500, 1000, 2000, 3000 \}$ and $B = 1000$ for burnin.  

For the Annealed SMC (A-SMC) runs, we used a linear/uniform annealing schedule with $T_a$ annealing steps, i.e. $\beta_k = \frac{k}{T_a}$ for the $k$th iteration. Rejuvenation at each iteration is performed for all experiments with $m= 10$ MALA moves with step size $\Delta t$.  Resampling was performed when the Effective Sample Size dropped below $0.5N$ with $N = 1000$ across all experiments.  The values adopted for the hyperparameters can be found in Table~\ref{tab:hyper}. 

\subsection{Further Results}
\label{app:asmcres}

\begin{figure}[h!]
\begin{center}
    \includegraphics[width=1\linewidth]{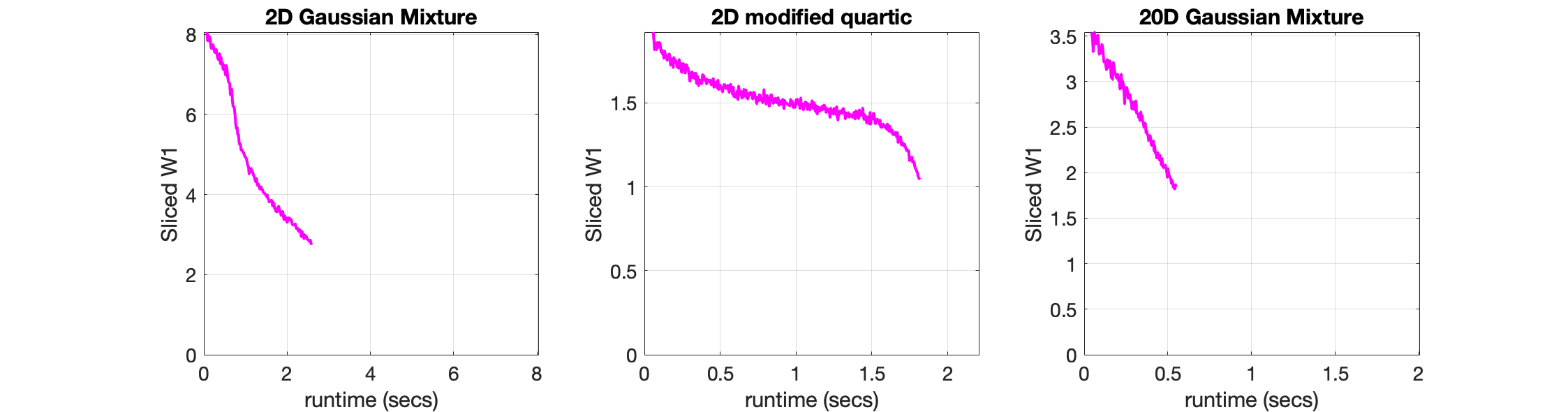}
\caption{Summary of average Sliced Wasserstein-1 (Sliced W1) distance against runtime for Annealed SMC, from left to right: 2D Gaussian mixture, 2D modified quartic, 20D Gaussian mixture.}
\label{fig:SliceW1ASMC}
\end{center}
\end{figure}

\begin{figure}[h!]
\begin{center}
    \includegraphics[width=1\linewidth]{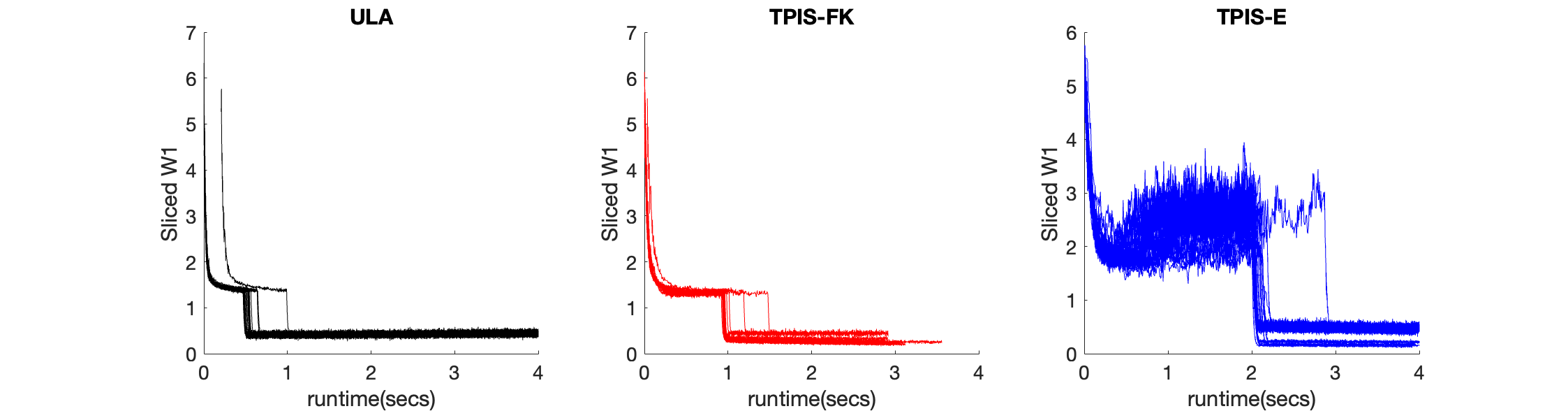}
\caption{Sliced Wasserstein-1 (Sliced W1) distance against runtime for the 50D Gaussian mixture target for 30 random initial conditions from left to right: ULA, TPISK-FK, TPIS-E}
\label{fig:SliceW150DGM}
\end{center}
\end{figure}

\paragraph{50D Gaussian mixture}
As a further higher dimensional experiment, we also consider a 50 dimensional version of the 20D Gaussian mixture experiment described in Appendix~\ref{app:desctargets}, generated in the same way by adding 48 dimensions instead of 18.  Results in terms of sliced W1 over 30 random initialisations are shown in Figure~\ref{fig:SliceW150DGM} and both TPIS methods once again improve on ULA. for the same runtime.  As discussed for the 20D Gaussian mixture, the TPIS-FK has a tendency to relax onto a single dominant reaction path compared to the TPIS-FK.  This leads to reduced variability between runs, but with performance only slightly better than ULA.  On the other hand, greater variability between runs is visible for the TPIS-E, which can be attributed to its identification of more transition pathways.  This does however lead to improved sample quality compared to ULA over many (though not all) of the runs. 

\begin{table}
  \caption{Hyperparameters adopted for different methods across experiments. For the synthetic targets, $\beta$ refers to the temperature used during the path sampling phase, since $\beta = 1$ after that. For Lennard Jones, $\beta_1,\beta_2$ refers to temperature during and after path sampling phase respectively.}
  \label{tab:hyper}
  \centering
 % \begin{tabular}{lllll}
 \begin{tabular}{ c  c  c cc}
    \toprule
    Method &  \shortstack{2D Gaussian \\ Mixture}  & \shortstack{2D modified \\ Quartic}  & \shortstack{20D Gaussian \\ Mixture}  & \shortstack{Lennard Jones}  \\
    \midrule
    TPIS-E & \shortstack{$\beta = 0.2$ \\$\Delta t_1 = 10^{-3}$ \\ $\Delta t_2 = 1.2 \Delta t_1$} & \shortstack{$\beta = 0.1$ \\$\Delta t_1 = 10^{-3}$ \\ $\Delta t_2 = 0.5\Delta t_1$}  & \shortstack{$\beta = 0.1$ \\$\Delta t_1 = 0.01$ \\ $\Delta t_2 = 2\Delta t_1$}  & \shortstack{$\beta_1 = 3, \beta_2 = 20$ \\$\Delta t_1 =10^{-3} $ \\ $\Delta t_2 = \Delta t_1$}  \\
    \midrule
    TPIS-FK & \shortstack{$\beta = 0.2$ \\$\Delta t_1 = 10^{-3}$}  & \shortstack{$\beta = 0.1$ \\$\Delta t_1 = 10^{-3}$}   & \shortstack{$\beta = 0.1$ \\$\Delta t_1 = 0.01$}  & \shortstack{$\beta_1 = 3, \beta_2 = 20$ \\$\Delta t_1 = 10^{-3}$} \\
    \midrule
    ULA & \shortstack{$\beta = 0.2$ \\$\Delta t = 10^{-3}$}   & \shortstack{$\beta = 0.1$ \\$\Delta t = 10^{-3}$} & \shortstack{$\beta =0.1 $ \\$\Delta t = 0.01$} & \shortstack{$\beta_1 = 3, \beta_2 = 20$ \\$\Delta t = 10^{-3}$} \\
    \midrule
     PT-HMC     &    $\beta \in \{1, 0.6, 0.2\}$   & $\beta \in \{1, 0.6, 0.2\}$ & \shortstack{$\beta_1 \in \{1, 0.8, 0.6$ \\$0.45, 0.3, 0.2 \}$}  & $ \frac{\beta}{20} \in \{20, 10, 3, 1, 0.5, 0.2\}$  \\
      \midrule
     A-SMC     &    \shortstack{$T_a = 800$ \\ $\Delta t = 10^{-2}$}    &  \shortstack{$T_a = 1000$ \\ $\Delta t = 5 \times 10^{-4}$}   &  \shortstack{$T_a = 500$ \\ $\Delta t = 10^{-2}$}   & -- \\
    \bottomrule
  \end{tabular}
\end{table}

\subsection{Lennard Jones}
\label{app:lenjones}
The Lennard Jones potential describes a molecular system with a simple pairwise interacting energy landscape.  It is typically studied in 2D or 3D with an arbitrary number of atoms.  Here we consider the 7-atom Lennard--Jones cluster in 2 dimensions, where the potential is given by 
\begin{align*}
    V (x^1, . . . , x^7) = \sum_{i<j} 4\epsilon \Biggl[ \biggl( \frac{\sigma}{\| x^i  - x^j\|} \biggr)^{12} - \biggl( \frac{\sigma}{\| x^i  - x^j\|} \biggr)^6\Biggr]  ,
\end{align*}
where $x^i \in \mathbb{R}^2, \enskip i = 1, . . . , 7,$ denote the coordinates of the $i$th atom. To ensure consistency with previous works, we set $\sigma = \epsilon = 1$. A particular arrangement of these 7 atoms describes a single `particle' in any sampling algorithm, and one expects arrangements with lower $V$ to be generated more frequently. Note also that atomic configurations are identified uniquely up to rotation, translation, reflection and re-labelling.  Therefore, we work in a reduced system of dimension 11 whereby $x^1$ is fixed at the origin, $x^2 = [0, r]$ with $r > 0$ and $x^3$ must have non-negative $y$ coordinate.  These restrictions mean that particles are now forced to lie in $\Omega \subset \mathbb{R}^{11}$, meaning that reflecting boundary conditions are required for diffusion dynamics that typically evolve on $\mathbb{R}^d$.  Nevertheless, we found that this approach allows to sample unique configurations more effectively than working in dimension 14.       

\begin{figure}[ht]
    \centering
        \includegraphics[width=0.3\textwidth]{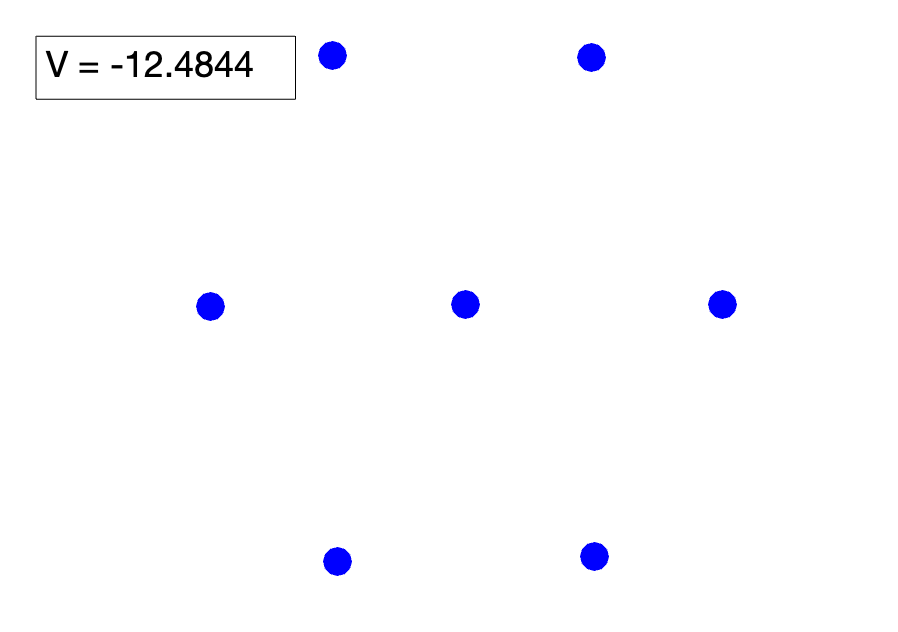}
        \caption{Atomic structure with lowest energy identified by TPIS-E.  This is close in shape to heptagon structure of the global minimum with $V = -12.535$.}\label{fig:LJ_global}
\end{figure}

\begin{figure}[ht]
    \centering
        \includegraphics[width=1\textwidth]{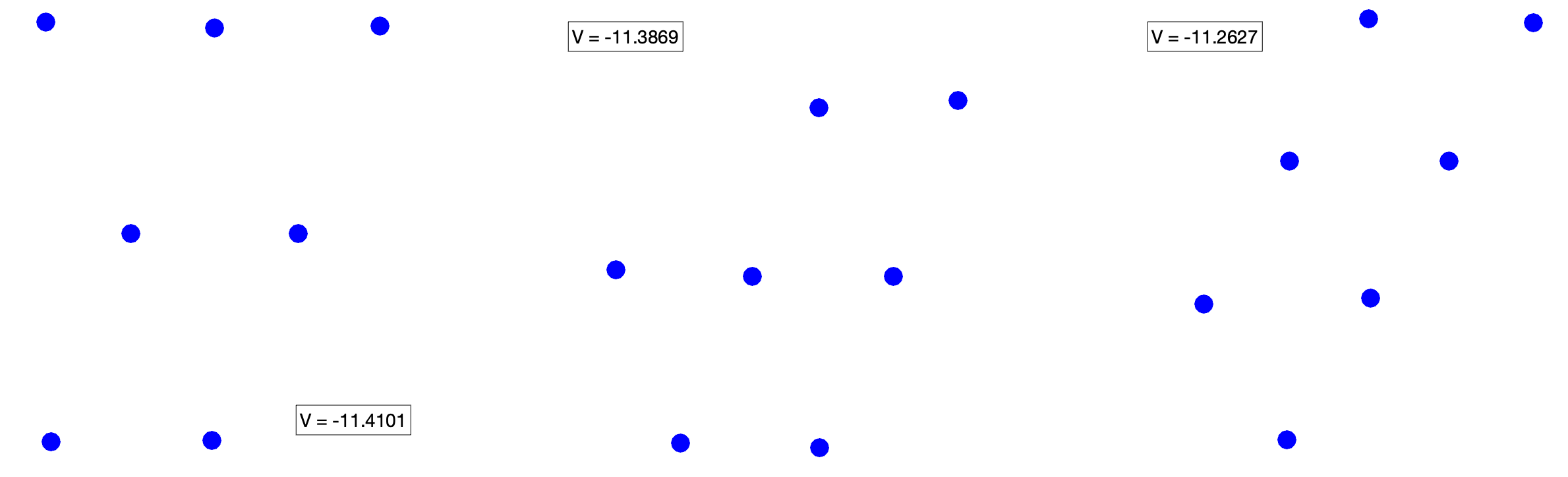}
        \caption{Atomic structures identified by TPIS-E close to known local minima.  The precise local minimum values of $V$ from \cite{Dellago1998TPS} corresponding to the plotted configurations (from left to right) are $-11.501, -11.477, -11.403$ respectively.}\label{fig:LJ_local}
\end{figure}

\begin{figure}[ht]
    \centering
        \includegraphics[width=0.3\textwidth]{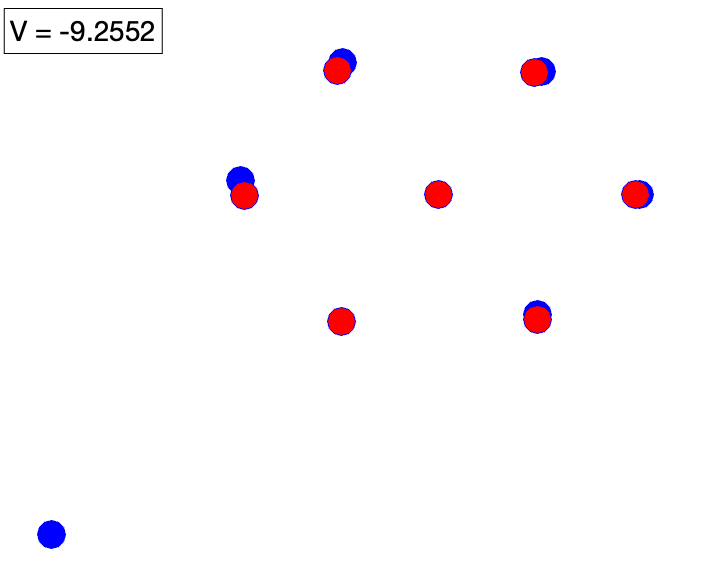}
        \caption{Higher energy atomic structure identified by TPIS-E corresponding to a transition state.  The lowest energy state is shown in red for comparison, where all but one of the atoms overlap closely with the higher energy structure.}\label{fig:LJ_higher}
\end{figure}

Experiments were carried out to sample from $e^{-\beta V}$ with $\beta = 20$, representing a low temperature regime ($\beta^{-1} = 0.05$).  The low temperature regime is a challenging setting whereby energy barriers are exaggerated. 
Figures~\ref{fig:LJ_global}-\ref{fig:LJ_higher} show schematically the atomic structures identified by the TPIS-E.  The well-known heptagonal structure of the global minimum is identified up to small deformations.  Other peaks in Figure~\ref{fig:LJenergyhist} near $\approx -11$ correspond to known local minima as shown in Figure~\ref{fig:LJ_local}.  Other peaks at $\approx -10$ and $-9$ correspond to transition states, as shown in Figure~\ref{fig:LJ_higher}, where the lowest energy configuration is shown in red.

\end{document}